\ifdefined\pdfminorversion\pdfminorversion=7\relax\fi
\documentclass{article}

\usepackage{iclr2027_conference,times}
\usepackage{amsmath,amsfonts,bm}

\def\eqref#1{equation~\ref{#1}}
\def\1{\bm{1}}

\DeclareMathAlphabet{\mathsfit}{\encodingdefault}{\sfdefault}{m}{sl}
\SetMathAlphabet{\mathsfit}{bold}{\encodingdefault}{\sfdefault}{bx}{n}

\usepackage{amsmath}
\usepackage{amssymb}
\usepackage{array}
\usepackage{booktabs}
\usepackage{etoolbox}
\usepackage{float}
\usepackage{graphicx}
\usepackage{multirow}
\usepackage{wrapfig}
\usepackage{placeins}
\usepackage{tikz}
\usetikzlibrary{arrows.meta,calc,fit,positioning,shapes.geometric}
\usepackage{xcolor}
\usepackage{colortbl}
\usepackage{hyperref}
\usepackage{url}
\hypersetup{
  hidelinks,
  pdftitle={Progress-aware Visual Token Pruning for Efficient Vision-Language-Action Manipulation},
  pdfauthor={Wentao Huang, Jie Liu, Joaquin Vanschoren}
}

\definecolor{progressblue}{RGB}{226,239,250}
\definecolor{freshgreen}{RGB}{229,244,234}
\definecolor{gateorange}{RGB}{252,239,220}
\definecolor{coregray}{RGB}{240,240,240}
\definecolor{pcnavy}{RGB}{38,68,96}
\definecolor{pcblue}{RGB}{224,238,249}
\definecolor{pcblueedge}{RGB}{76,126,168}
\definecolor{pcteal}{RGB}{224,242,238}
\definecolor{pctealedge}{RGB}{49,132,119}
\definecolor{pcgold}{RGB}{252,239,205}
\definecolor{pcgoldedge}{RGB}{194,139,35}
\definecolor{pcpurple}{RGB}{239,232,247}
\definecolor{pcpurpleedge}{RGB}{126,87,155}
\definecolor{pcred}{RGB}{238,116,116}

\newcommand{\method}{ProgPrune}
\newcommand{\ours}{\textbf{\method}}
\newcolumntype{L}[1]{>{\raggedright\arraybackslash}p{#1}}

\AtBeginEnvironment{table}{\setlength{\belowcaptionskip}{5pt}}

\title{Progress-aware Visual Token Pruning for Efficient Vision-Language-Action Manipulation}

\newcommand{\authorline}[1]{\makebox[\dimexpr\textwidth-2\tabcolsep\relax][c]{#1}}
\newcommand{\authorcontact}[1]{\href{mailto:#1}{\texttt{#1}}}
\author{%
  \authorline{\large Wentao Huang\textsuperscript{1}\qquad
              Jie Liu\textsuperscript{2}\qquad
              Joaquin Vanschoren\textsuperscript{2}}\\[1pt]
  \authorline{\normalfont\rule{0pt}{9.7pt}\textsuperscript{1}\,Xi'an Jiaotong University\qquad
              \textsuperscript{2}\,Eindhoven University of Technology}\\[1pt]
  \authorline{\normalfont\small\authorcontact{2243111680@stu.xjtu.edu.cn}\quad
              \authorcontact{j.liu9@tue.nl}\quad
              \authorcontact{j.vanschoren@tue.nl}}%
}

\iclrfinalcopy
\makeatletter
\patchcmd{\@maketitle}{\lhead{Published as a conference paper at ICLR 2027}}{\lhead{Preprint}}{}{\PackageError{preprint}{Header patch failed}{}}
\patchcmd{\@maketitle}{\vskip 0.3in minus 0.1in}{\vskip\dimexpr 0.3in-15pt\relax minus 0.1in}{}{\PackageError{preprint}{Author spacing patch failed}{}}
\makeatother

\begin{document}

\maketitle
\lhead{Preprint}

\begin{abstract}
Vision-language-action (VLA) models have shown great promise for embodied AI,
yet repeatedly processing hundreds of visual tokens during robot execution
incurs substantial computational overhead. Existing pruning methods reduce
this cost by retaining task-relevant visual tokens and discarding irrelevant
ones. However, the retention priority of task-relevant evidence changes with
execution progress, particularly in long-horizon manipulation involving
multiple subtasks.
To address this issue, we introduce \method{}, a training-free method that adapts
visual-token pruning to execution progress.
Specifically, \method{} first parses instructions into ordered subtasks and uses execution feedback to track the active subtask and
its execution phase.
Guided by this progress, \method{} dynamically prioritizes visual tokens relevant to the
active subtask over those associated with completed or future subtasks.
This allows task-relevant but currently unnecessary tokens to be pruned,
while full-instruction guidance preserves global context.
As decoder representations evolve, we introduce Fresh-QK to recompute
progress-aware token relevance at successive pruning layers. This keeps later
pruning decisions from relying on outdated relevance estimates, without
additional forward passes.
Experiments on LIBERO, SimplerEnv, and CALVIN across multiple VLA architectures
show consistent 1.20--1.44$\times$ speedups improvement with competitive
task success rate.
Notably, ProgPrune achieves particularly strong efficiency on long-horizon tasks (e.g., LIBERO-Long and CALVIN), demonstrating its effectiveness of progress modeling in visual token pruning.
\end{abstract}

\section{Introduction}
\label{sec:introduction}

Vision-language-action (VLA) models have emerged as a promising paradigm for general-purpose robotic manipulation by transferring the semantic knowledge of large vision-language models to visuomotor control~\citep{brohan2022rt1,kim2024openvla,black2024pi0,kim2025openvlaoft}. Leveraging large-scale robot datasets~\citep{oneill2024openx}, VLA models jointly process visual observations and natural-language instructions to generate low-level actions, enabling robots to perform complex tasks across diverse scenarios.
However, during closed-loop execution, this multimodal design requires VLA models to repeatedly process hundreds of visual tokens, many of which are only weakly relevant to the current manipulation step.
Propagating the complete token sequence through the model therefore incurs considerable redundant computation and memory overhead, ultimately increasing inference latency~\citep{pei2025adp,wang2025specprune,liu2025vlapruner}.

Existing methods accelerate VLA inference via model lightweighting, quantization, early exiting, caching, and efficient action decoding~\citep{yue2024deervla,park2024qail,xu2025vlacache,kim2025openvlaoft}.
Among these approaches, visual-token pruning provides a promising solution that directly shortens the multimodal input sequence and can be applied without retraining the VLA backbone.
Typically, visual-token pruning methods reduce visual redundancy by retaining task-relevant tokens while discarding less relevant ones. Existing methods guide token selection or pruning decisions using spatial-semantic salience~\citep{li2025spvla}, text relevance combined with motion-based gating~\citep{pei2025adp}, global history and current-layer relevance~\citep{wang2025specprune}, or semantic relevance augmented with temporally smoothed action-decoding attention~\citep{liu2025vlapruner}.

\begin{figure}[t]
  \centering
  \includegraphics[width=\linewidth]{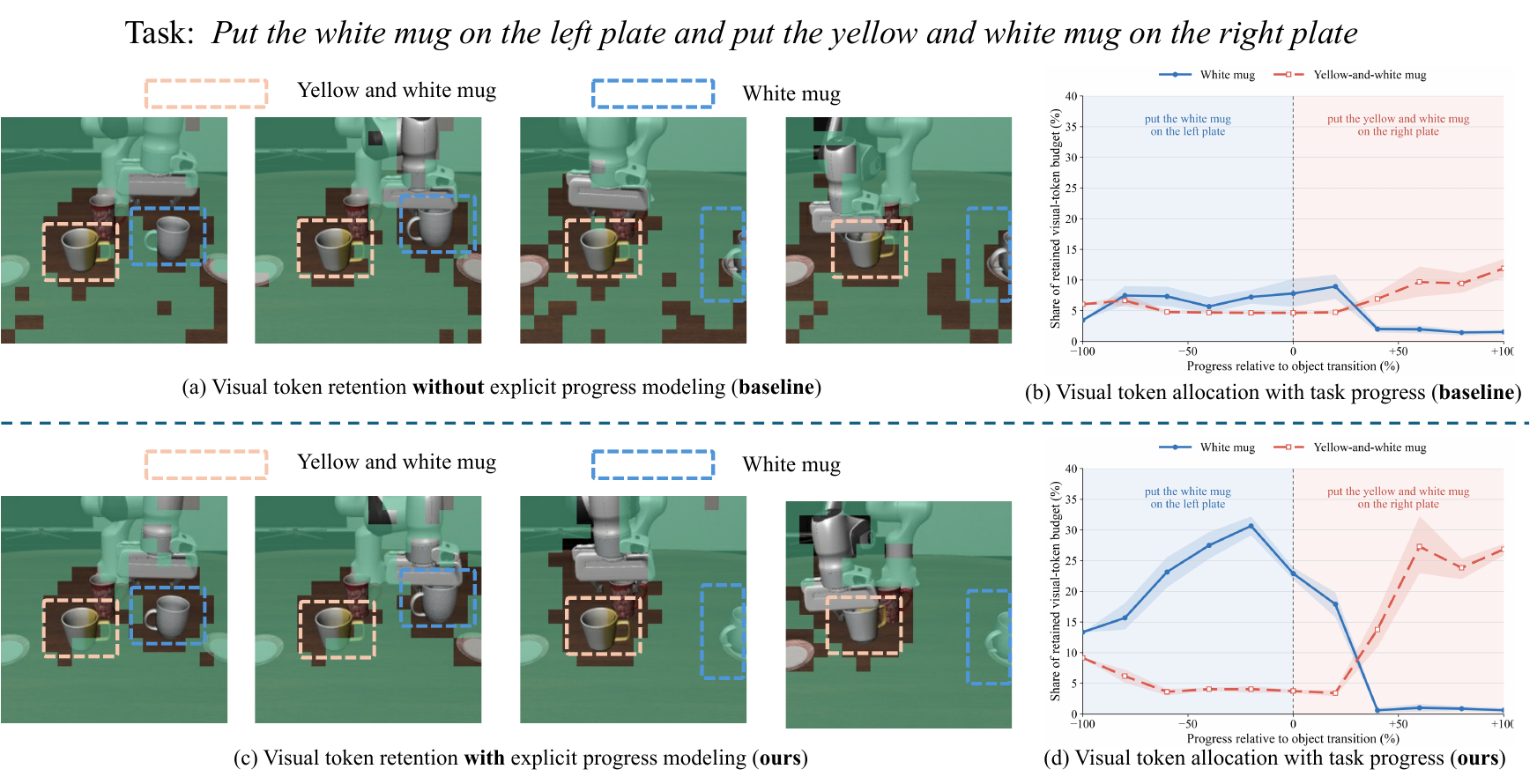}
  \vspace{-6mm}
  \caption{\textbf{Progress-agnostic versus progress-aware pruning.} For a two-subgoal task, the robot first places the white mug on the left plate and then the yellow-and-white mug on the right plate. Dashed boxes mark object regions; masked observations show retained visual tokens. \textbf{(a,b)} Pruning conditioned on the full instruction retains evidence for both subgoals and responds weakly to their transition. \textbf{(c,d)} By conditioning on the tracked active subtask, our method reallocates the fixed token budget from the completed white mug to the active yellow-and-white mug. Curves show each region's share of the retained-token budget, with episode-level variation shaded.}
  \label{fig:motivation}
\end{figure}

Despite these advances, existing visual-token pruning methods remain progress-agnostic and do not explicitly model how the retention priorities of task-relevant visual tokens evolve with task progress, particularly in long-horizon tasks comprising multiple subtasks.
Consider the task in Figure~\ref{fig:motivation}(a): place the white mug on the left plate, then the yellow-and-white mug on the right plate.
Visual tokens depicting the white mug and its interaction region should receive higher retention priority during the first subtask, with priority shifting to the yellow-and-white mug during the second.
However, Figure~\ref{fig:motivation}(b) shows little change in the two object regions' shares of the retained-token budget around the subtask transition: the completed white mug initially retains a larger share than the newly active yellow-and-white mug.
Under full-instruction scoring, evidence for the completed subtask may remain highly ranked because it is still relevant to the overall instruction, occupying budget needed by the active subtask.
We refer to this mismatch as \emph{progress-induced retention
staleness}: task-relevant visual evidence remains prioritized after it is no longer needed for the active subtask.
Addressing this problem requires a pruning mechanism that tracks task progress online and allocates the limited token budget primarily to visual evidence relevant to the active subtask.

To address this challenge, we introduce \textbf{ProgPrune}, a training-free, plug-and-play method that explicitly achieves progress-aware visual-token pruning for efficient VLA manipulation.
ProgPrune first parses the instruction into ordered manipulation subtasks and uses gripper, end-effector, and action feedback to track the active subtask and its execution phase.
The tracked progress determines which instruction context guides token selection, giving priority to visual evidence for the active subtask over evidence associated only with completed or future subtasks.
Full-instruction relevance complements this local guidance to preserve broader task context.
In Figure~\ref{fig:motivation}(c,d), ProgPrune initially prioritizes tokens depicting the white mug, then reduces their share and shifts emphasis to the yellow-and-white mug as the second subtask progresses.
This redistribution is more pronounced than under full-instruction scoring, allowing the limited token budget to follow the changing visual requirements of the current manipulation.
Since decoder representations also evolve across layers, relevance estimates computed at an earlier layer can become outdated.
ProgPrune therefore introduces Fresh-QK to recompute both relevance scores at successive pruning points using the current query and key projections.
Progress tracking thus updates the selection context across policy queries, while Fresh-QK updates token relevance across decoder layers, without additional forward passes.

We conduct extensive experiments on three manipulation benchmarks, i.e.,
LIBERO~\citep{liu2023libero}, SimplerEnv~\citep{li2024simpler}, and
CALVIN~\citep{mees2022calvin}, using OpenVLA-OFT~\citep{kim2025openvlaoft}
and CogACT~\citep{cogact2024}.
Across these benchmarks, ProgPrune achieves consistent $1.20$--$1.44\times$ 
speedups relative to dense inference while maintaining competitive
task success rate.
Notably, ProgPrune achieves particularly strong efficiency on long-horizon tasks, matching the dense policy's 94.2\% success rate on LIBERO-Long while achieving a $1.39\times$ overall speedup on LIBERO.
Additional experiments on long-horizon benchmark  RoboCasa365~\citep{nasiriany2026robocasa365} further demonstrate the generalization of our method (Appendix~\ref{app:additional-benchmarks}).

In a nutshell, our main contributions are summarized as follows:
\begin{itemize}
\item We propose ProgPrune, a plug-and-play pruning method
for VLA models that aligns visual token retention with task progress.
This allows task-relevant but currently unnecessary visual tokens to be pruned, leaving more capacity for evidence needed by the active subtask.

\item We introduce Fresh-QK to maintain progress-aware token selection
as decoder representations evolve. 
It refreshes relevance from live query--key projections at each pruning layer without additional forward passes.

\item Extensive experiments across diverse manipulation benchmarks and VLA
models demonstrate that ProgPrune achieves consistent speedups improvement over dense inference while maintaining
competitive task performance.

\end{itemize}

\section{Related Work}
\label{sec:related}

\paragraph{Vision-Language-Action (VLA) Models.}
Vision-language-action (VLA) models extend pretrained vision-language models to robotic manipulation by generating actions conditioned on visual observations and natural-language instructions.
Early works such as RT-1 and RT-2~\citep{brohan2022rt1,brohan2023rt2} demonstrate the scalability and semantic generalization of large robot policies, while Open X-Embodiment~\citep{oneill2024openx} enables cross-task and cross-embodiment learning from large-scale robot demonstrations.
Recent models further explore different action representations and decoding mechanisms, including discretized action tokens in OpenVLA~\citep{kim2024openvla}, continuous parallel action decoding in OpenVLA-OFT~\citep{kim2025openvlaoft}, and diffusion-based action generation in CogACT~\citep{cogact2024}.
Despite these advances, repeatedly processing dense visual-token sequences during closed-loop execution incurs substantial computational cost, motivating visual-token pruning for more efficient VLA inference in this work.
\paragraph{Efficient Robotic Manipulation.}
Recent studies have improved the efficiency of robotic manipulation policies by exploiting redundancy in action generation and sequential observations.
OpenVLA-OFT accelerates action generation through parallel decoding and action chunking~\citep{kim2025openvlaoft}, while VLA-Cache reuses the representations of visual tokens that remain stable across consecutive observations~\citep{xu2025vlacache}.
EfficientVLA jointly reduces redundant language-model layers, visual tokens, and intermediate computations in diffusion-based action heads~\citep{yang2025efficientvla}.
Other methods adapt computation to the current control state: SP-VLA combines action-aware model scheduling with spatial-semantic token pruning~\citep{li2025spvla}; ADP adjusts token retention ratios according to recent robot motion~\citep{pei2025adp}; SpecPrune-VLA integrates historical and current information with layer-wise pruning~\citep{wang2025specprune}; and VLA-Pruner combines semantic relevance with temporally smoothed action-level importance~\citep{liu2025vlapruner}.
However, these methods do not explicitly account for task progress, so task-relevant but currently unnecessary visual tokens may continue to occupy the limited retention budget. 
Our method addresses this limitation by tracking execution progress and prioritizing visual evidence for the active subtask.

\paragraph{Progress Awareness in VLA Models.}
Recent work has introduced progress awareness to improve long-horizon embodied reasoning and control.
PALM~\citep{palm2026} learns affordance representations and continuous within-subtask progress, ProgressLM~\citep{progresslm2026} investigates progress reasoning in vision-language models, and See, Plan, Rewind~\citep{spr2026} grounds instructions into spatial milestones for progress monitoring and failure recovery.
These methods use progress primarily to improve task reasoning or policy behavior rather than inference efficiency.
For efficient VLA inference, ADP~\citep{pei2025adp} uses robot motion to determine when and how aggressively visual tokens should be pruned, while continuing to evaluate their relevance against the full instruction.
In contrast, ProgPrune uses execution feedback to track the active subtask and its execution phase, prioritizing the corresponding visual evidence within the available token budget.

\section{Methodology}
\label{sec:method}

\begin{figure}[t]
  \centering
  \includegraphics[width=\linewidth]{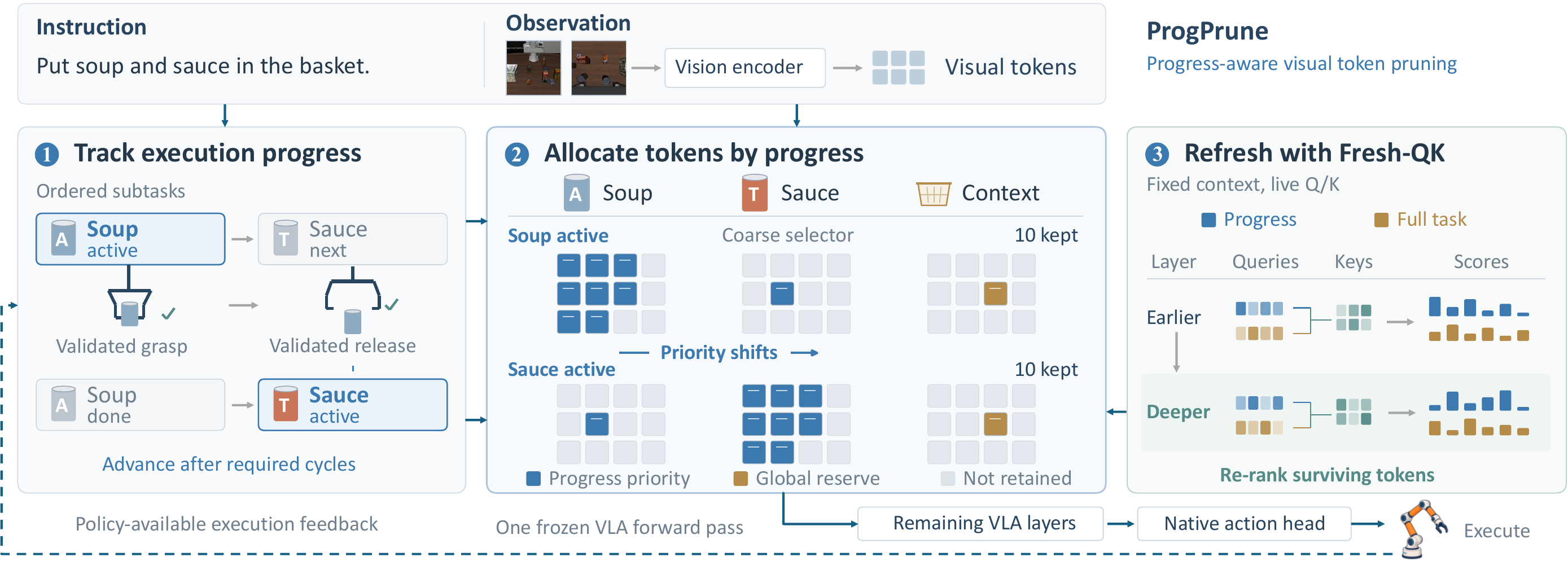}
  \vspace{-2mm}
  \caption{\textbf{Progress-aware Visual Token Pruning (\method{}).}
  \method{} uses execution feedback to prioritize visual tokens for the active
  subtask over those for completed or future subtasks, while full-instruction
  guidance preserves global context. Fresh-QK refreshes relevance across
  pruning layers to maintain this progress-aware selection as decoder
  representations evolve within the same forward pass. The soup-to-sauce
  example uses an illustrative 10-token budget.}
  \label{fig:method-overview}
\end{figure}

Figure~\ref{fig:method-overview} illustrates our proposed \textbf{Progress-aware Visual Token Pruning (ProgPrune)}.
We first parse the instruction into ordered subtasks and use execution
feedback to track the active subtask and its execution phase. Guided by this
progress, we prioritize visual tokens relevant to the active subtask over
those associated with completed or future subtasks. This allows task-relevant
but currently unnecessary tokens to be pruned, while full-instruction guidance
preserves global context. As decoder representations evolve, Fresh-QK
recomputes progress-conditioned and full-instruction relevance from current
query--key projections at successive pruning layers. This keeps later pruning
decisions from relying on outdated relevance estimates, without additional
forward passes.

\subsection{Problem Formulation}
\label{sec:problem_formulation}

Consider a frozen VLA at a pruning point with $N$ surviving visual tokens.
Their hidden states form $\mathbf V\in\mathbb R^{N\times d}$, where $d$ is
the hidden dimension and $\mathcal I=\{1,\ldots,N\}$ indexes its rows at this
pruning point.
Given a retention budget $K\in\{1,\ldots,N\}$, the selector constructs a
reduced visual sequence for the downstream decoder:
\begin{equation}
\mathbf V_{\mathrm{keep}}=\mathbf V[\mathcal S],
\qquad \mathcal S\subseteq\mathcal I,
\qquad |\mathcal S|=K.
\label{eq:token_selection}
\end{equation}
The subset $\mathcal S$ should preserve the evidence required for the current
action within the available budget. Indexing by $\mathcal S$ gathers the
corresponding rows in their original sequence order. All nonvisual tokens are
retained, and successive pruning stages operate on the surviving visual tokens.

The budget is specified for each policy query and pruning layer by the routing
schedule. Unless otherwise stated, quantities refer to the current pruning
point, with query and layer indices omitted. The index $t$ denotes policy
queries, which may predict multi-step action chunks.

\subsection{Execution-Grounded Progress Tracking}
\label{sec:progress_tracking}

\paragraph{Execution state.}
Visual requirements change both between subtasks and within a manipulation
cycle. ProgPrune therefore tracks the active subtask together with its execution
phase. A deterministic parser maps each instruction to an ordered subtask
sequence $\mathcal G$. Each subtask specifies a manipulation type and cycle
count, together with source, target, and context spans in the instruction.
Parsing and initialization of $z_0$ occur at each new instruction; ambiguous
parses or unsupported transition structures yield a single whole-instruction
subtask.

Let $e_t$ denote execution evidence available before policy query $t$, obtained
from temporally filtered gripper commands, gripper width, and motion feedback.
The progress state evolves according to
\begin{equation}
z_t=(p_t,\phi_t,c_t),
\qquad z_t=\mathcal T(z_{t-1},e_t;\mathcal G),
\label{eq:progress_transition}
\end{equation}
where $p_t$ identifies the current subtask during execution, $\phi_t$ denotes
its execution phase, and $c_t$ counts completed cycles within that subtask.
The phase takes values in \textsc{Source}, \textsc{Target}, \textsc{Action},
\textsc{Continuous}, and \textsc{Complete}. The deterministic transition
function $\mathcal T$ encodes the rules associated with the parsed subtasks.
For pick-and-place operations, a validated grasp changes the phase from
\textsc{Source} to \textsc{Target}; a subsequent validated release increments
the cycle count. Advancement to the next subtask requires completion of the
specified number of cycles. Action subtasks use conservative motion-and-settle
events, and \textsc{Complete} is absorbing. Ambiguous evidence delays
advancement or yields coarser context. Tracking relies on policy-available
feedback without access to rewards, privileged object poses, or simulator
success predicates. These transitions reflect feedback-based event estimates,
and the state is fixed within each forward pass.

\paragraph{Progress-conditioned instruction context.}
The state $z_t$ selects instruction spans associated with the active subtask
and its execution phase. The default context also includes the full previous
subtask, when available; progress conditioning therefore does not exclude all
completed-subtask evidence. Spatial relations and follow-up actions may retain
joint source--target spans or the complete current-subtask context.
Character offsets align these spans with the original instruction tokens.
Let $\mathcal R$ denote the selected character positions, $\mathcal P_j$ the
positions covered by token $j$, and $\mathcal J_{\mathrm{all}}=\{1,\ldots,L\}$
the indices of all $L\geq1$ instruction tokens. The active text set is
\begin{equation}
\mathcal J_{\mathrm{act}}=
\begin{cases}
\{j\in\mathcal J_{\mathrm{all}}:\mathcal P_j\cap\mathcal R\neq\varnothing\},
& \text{valid context},\\
\mathcal J_{\mathrm{all}}, & \text{otherwise}.
\end{cases}
\label{eq:text_context}
\end{equation}
Validity requires successful parsing and nonempty token alignment; otherwise,
selection reverts to full-instruction guidance. Thus, both text sets are
nonempty, and scoring leaves the original instruction tokens unchanged.

\subsection{Fresh-QK: Layer-Wise Relevance Refresh}
\label{sec:fresh_qk}

Even with the progress state fixed during a policy query, multimodal
representations continue to evolve across decoder layers. Reusing an early
ranking can therefore leave later pruning decisions based on outdated
relevance estimates. Fresh-QK recomputes progress-conditioned and
full-instruction relevance at subsequent pruning points using the current
query and key projections.

Let $\mathbf q_j^h,\mathbf k_i^h\in\mathbb R^{d_h}$ denote the query of
instruction token $j$ and the key of visual token $i$ for query head $h$.
There are $H$ query heads; in grouped-query attention, $\mathbf k_i^h$ denotes
the corresponding key, which may be shared across heads. The mean query vector
for text context $r$ is
\begin{equation}
\bar{\mathbf q}_r^h
=\frac{1}{|\mathcal J_r|}\sum_{j\in\mathcal J_r}\mathbf q_j^h,
\qquad r\in\{\mathrm{act},\mathrm{all}\}.
\label{eq:query_centroid}
\end{equation}
The relevance of visual token $i$ to this context is defined by the mean
scaled query--key similarity across heads:
\begin{equation}
s_i^r
=\frac{1}{H}\sum_{h=1}^{H}
\frac{\langle\bar{\mathbf q}_r^h,\mathbf k_i^h\rangle}{\sqrt{d_h}},
\qquad i\in\mathcal I.
\label{eq:fresh_qk}
\end{equation}
The scores $s_i^{\mathrm{act}}$ and $s_i^{\mathrm{all}}$ share the same visual
keys and differ in their textual conditioning. By linearity,
Equation~\ref{eq:fresh_qk} averages raw scaled QK similarities over the selected
instruction tokens and attention heads. These are unnormalized scores, not
averages of softmax attention weights.

At deeper pruning points, the mean queries and scores are computed from live Q/K
projections in the ongoing decoder pass. Their computation costs
$\mathcal O((L+N)H d_h)$, excluding the existing projections and token selection,
and avoids materializing a full text-to-vision score matrix. No learned scorer
or additional decoder pass is required. Progress tracking thus adapts the
textual condition across policy queries, while Fresh-QK updates relevance
estimates at subsequent decoder pruning points.

\subsection{Routed Budgets and Token Selection}
\label{sec:progress_selection}

ProgPrune follows ADP's action-aware routing principle~\citep{pei2025adp} to
choose between two pruning schedules. The coarse branch prunes at entry and
again at a deeper layer, whereas the coverage-preserving branch retains the
full visual sequence until a later pruning point. Within this schedule,
instruction structure controls entry protection, and the two relevance scores
determine which tokens are retained under the assigned budgets.

\paragraph{Instruction-dependent entry budget.}
The entry budget $K_{\mathrm{ent}}=\operatorname{round}(\kappa_t N_{\mathrm{ent}})$
scales the visual-token count $N_{\mathrm{ent}}$ at the first pruning point.
On the coarse branch, the keep ratio depends on instruction structure:
\begin{equation}
\kappa_t=
\begin{cases}
\kappa_{\mathrm{base}},
& \text{reliable multi-subtask or multi-cycle parse},\\
\kappa_{\mathrm{atomic}},
& \text{reliable single-subtask, single-cycle parse},\\
\kappa_{\mathrm{fallback}},
& \text{unreliable parse with whole-instruction fallback}.
\end{cases}
\label{eq:entry_protection}
\end{equation}
Reliability requires the parser to support the instruction's subtask and
transition structure. We impose
$0<\kappa_{\mathrm{base}}<\kappa_{\mathrm{atomic}}<
\kappa_{\mathrm{fallback}}\leq1$, assigning larger entry budgets when
structured progress guidance is limited. Throughout the reported evaluations,
we use the fixed default
$(\kappa_{\mathrm{base}},\kappa_{\mathrm{atomic}},
\kappa_{\mathrm{fallback}})=(0.60,0.75,0.90)$. This tuple is treated as an
empirical accuracy--compute operating point and is not adapted per task.

\paragraph{Progress-conditioned selection with a global reserve.}
To account for instruction-wide context alongside the active subtask and phase,
the coarse branch reserves a fraction $\beta\in[0,1]$ of the budget for
full-instruction relevance, with $\beta=0.1$ by default. For a single
candidate pool, the active and reserve allocations are
\begin{equation}
K_{\mathrm{act}}=\operatorname{round}((1-\beta)K),
\qquad K_{\mathrm{res}}=K-K_{\mathrm{act}}.
\label{eq:reserve_budget}
\end{equation}
Let $\operatorname{TopK}(s,\mathcal I,k)$ return exactly $k$ distinct
highest-scoring indices from $\mathcal I$ for $0\leq k\leq|\mathcal I|$,
with $\varnothing$ for $k=0$. The resulting selection is
\begin{equation}
\begin{aligned}
\mathcal S_{\mathrm{act}}
&=\operatorname{TopK}(s^{\mathrm{act}},\mathcal I,K_{\mathrm{act}}),\\
\mathcal S
&=\mathcal S_{\mathrm{act}}\cup
\operatorname{TopK}(s^{\mathrm{all}},\mathcal I\setminus\mathcal S_{\mathrm{act}},K_{\mathrm{res}}).
\end{aligned}
\label{eq:progress_selection}
\end{equation}
Drawing the reserve from unselected candidates allocates capacity to
instruction-wide relevance within the prescribed budget. The endpoints
$\beta=0$ and $\beta=1$ recover
pure progress-conditioned and pure full-instruction selection, respectively.
On the coarse branch, multi-view candidates are partitioned into camera-specific
sets $\mathcal I_v$, with integer budgets $K_v$ and selected sets
$\mathcal S_v$ satisfying
\begin{equation}
\sum_v K_v=K,
\qquad 0\leq K_v\leq|\mathcal I_v|,
\qquad \mathcal S=\bigcup_v\mathcal S_v.
\label{eq:multiview_selection}
\end{equation}
Equations~\ref{eq:reserve_budget}--\ref{eq:progress_selection} are applied
independently to each pair $(\mathcal I_v,K_v)$, with allocation rounding
performed within each view before the selected sets are combined.

\paragraph{Coverage-preserving selection.}
For contact-sensitive motion, the coverage branch protects a spatially
distributed core $\mathcal C\subseteq\mathcal I$, with $|\mathcal C|\leq K$,
then fills the remaining slots by relevance. Let $R=K-|\mathcal C|$,
$R_{\mathrm{act}}=\operatorname{round}((1-\beta)R)$, and
$R_{\mathrm{res}}=R-R_{\mathrm{act}}$. The selected set is
\begin{equation}
\begin{aligned}
\mathcal S_{\mathrm{act}}^{\mathcal C}
&=\operatorname{TopK}(s^{\mathrm{act}},\mathcal I\setminus\mathcal C,R_{\mathrm{act}}),\\
\mathcal S
&=\mathcal C\cup\mathcal S_{\mathrm{act}}^{\mathcal C}\cup
\operatorname{TopK}(s^{\mathrm{all}},\mathcal I\setminus(\mathcal C\cup\mathcal S_{\mathrm{act}}^{\mathcal C}),R_{\mathrm{res}}).
\end{aligned}
\label{eq:coverage_selection}
\end{equation}
Selection and quota rounding are independent per view. Both rules retain
exactly $K$ distinct tokens; on the coverage branch, $\beta$ allocates the
full-instruction reserve from the residual budget outside the core.
Both branches thus prioritize visual evidence for the active subtask
while preserving global task context within their assigned token budgets.

\section{Experiments}
\label{sec:experiments}

\subsection{Experimental setup}

\paragraph{Simulation Benchmarks and Platforms.}
We evaluate ProgPrune on three widely-used simulated robotic manipulation benchmarks: LIBERO~\citep{liu2023libero}, SimplerEnv~\citep{li2024simpler}, and CALVIN~\citep{mees2022calvin}.
On LIBERO, we evaluate suite-specific OpenVLA-OFT checkpoints~\citep{kim2025openvlaoft} across the Spatial, Object, Goal, and Long suites, with 500 episodes per suite.
LIBERO-Long serves as the primary testbed for progress-aware pruning because its long-horizon tasks involve multiple subtasks.
On SimplerEnv, we evaluate OpenVLA-OFT on the Bridge/WidowX tasks and
CogACT~\citep{cogact2024}, using the released CogACT-Base checkpoint, on the
Google Robot tasks as an additional architecture control.
On CALVIN, we evaluate the RLinf policy path over 1,000 five-task sequences.
For every protocol, we preserve the checkpoint-specific visual inputs, processor, action representation, and decoding.

\paragraph{Baselines.}
We compare ProgPrune against the corresponding dense policy and representative training-free acceleration methods.
General visual-token pruning baselines include FastV~\citep{chen2024fastv}, DivPrune~\citep{alvar2025divprune}, and SparseVLM~\citep{zhang2024sparsevlm};
VLA-specific baselines include VLA-Cache~\citep{xu2025vlacache},
EfficientVLA~\citep{yang2025efficientvla}, SpecPrune-VLA~\citep{wang2025specprune}, and
VLA-ADP~\citep{pei2025adp}. VLA-ADP is our closest baseline: it uses robot motion to control pruning aggressiveness but estimates token relevance from the full instruction
throughout execution. 

\paragraph{Evaluation Metrics.}
We report success rates on LIBERO and SimplerEnv, and chain-completion
rates ($\mathrm{SR}@1$--$\mathrm{SR}@5$) and average completed sequence
length on CALVIN.
Following VLA-ADP~\citep{pei2025adp}, analytical speedup is computed
as the ratio of dense to pruned LLM FLOPs.
We also report CUDA-synchronized decoder-prefill latency on an RTX A6000;
timing details and complete action-call measurements are provided in
Appendix~\ref{app:wall-clock}.

\subsection{Main Results}
\begin{table}[!t]
\caption{\textbf{Comparison results on LIBERO and CALVIN.} Success rates cover four
LIBERO suites or 1--5 consecutive CALVIN tasks; Avg.~Len. is the mean completed
sequence length. Speedup/FLOPs use dense-relative analytical LLM compute;
latency is decoder-prefill CUDA ms. $\dagger$: SR/FLOPs from
\citet[v3, Table~1]{wang2025specprune}, with speedup derived from FLOPs.
\textbf{Bold}/\underline{underlined} mark best/second-best per panel, including ties.}
\label{tab:performance-summary}
\centering
\fontsize{8.6}{9.1}\selectfont
\setlength{\tabcolsep}{2.0pt}
\renewcommand{\arraystretch}{1.00}
\setlength{\aboverulesep}{1.2pt}
\setlength{\belowrulesep}{1.2pt}
\begin{tabular}{lccccccccc}
\toprule
LIBERO benchmark & \multicolumn{4}{c}{Success Rate (\%)\,$\uparrow$} &
\multirow{2}{*}{Speedup\,$\uparrow$} &
\multirow{2}{*}{\shortstack{Latency\\[-1.5pt](ms)\,$\downarrow$}} & Avg. SR\,$\uparrow$ &
\multicolumn{2}{c}{FLOPs\,$\downarrow$} \\
\cmidrule(lr){2-5}
Method & Spatial & Object & Goal & Long & & & (\%) & \multicolumn{2}{c}{(\%)} \\
\midrule
OpenVLA-OFT & 98.2 & \textbf{98.2} & \underline{97.6} & \underline{94.2} & 1.00$\times$ & 98.82 & \underline{97.1} & \multicolumn{2}{c}{100.0} \\
+ FastV$^{\dagger}$ & 94.6 & 95.8 & 94.0 & 88.8 & \underline{1.75}$\times$ & -- & 93.3 & \multicolumn{2}{c}{\underline{57.0}} \\
+ DivPrune$^{\dagger}$ & 92.4 & 91.2 & 89.0 & 84.8 & \textbf{1.85}$\times$ & -- & 89.4 & \multicolumn{2}{c}{\textbf{54.0}} \\
+ SparseVLM$^{\dagger}$ & 96.8 & 94.2 & \underline{97.6} & 93.6 & 1.30$\times$ & -- & 95.6 & \multicolumn{2}{c}{77.0} \\
+ VLA-Cache & 98.2 & \underline{98.0} & 97.2 & \textbf{94.4} & 1.20$\times$ & 100.40 & 97.0 & \multicolumn{2}{c}{83.0} \\
+ VLA-ADP & \textbf{99.4} & \underline{98.0} & 96.4 & 91.2 & 1.23$\times$ & \underline{83.99} & 96.3 & \multicolumn{2}{c}{81.3} \\
\rowcolor{pcpurple}
+ \ours{} & \underline{98.8} & 97.6 & \textbf{98.0} & \underline{94.2} & 1.39$\times$ & \textbf{83.42} & \textbf{97.2} & \multicolumn{2}{c}{71.8} \\
\midrule
CALVIN benchmark & \multicolumn{5}{c}{Success Rate (\%)\,$\uparrow$} &
\multirow{2}{*}{Avg. Len.\,$\uparrow$} &
\multirow{2}{*}{Speedup\,$\uparrow$} &
\multirow{2}{*}{\shortstack{Latency\\[-1.5pt](ms)\,$\downarrow$}} & FLOPs\,$\downarrow$ \\
\cmidrule(lr){2-6}
Method & SR@1 & SR@2 & SR@3 & SR@4 & SR@5 & & & & (\%) \\
\midrule
OpenVLA-OFT & 92.8 & \textbf{83.6} & \textbf{73.5} & \textbf{62.8} & \textbf{55.1} & \textbf{3.678} & 1.00$\times$ & 84.24 & 100.0 \\
+ VLA-Cache & 92.5 & 82.2 & 72.1 & 61.7 & \underline{54.6} & 3.631 & \underline{1.21}$\times$ & 108.36 & \underline{82.9} \\
+ SpecPrune-VLA & \underline{93.3} & 81.4 & 68.5 & 56.0 & 49.6 & 3.488 & \textbf{1.71}$\times$ & 97.00 & \textbf{58.5} \\
+ VLA-ADP & 92.4 & 81.5 & 70.3 & 60.9 & 52.5 & 3.576 & 1.14$\times$ & \underline{77.12} & 88.0 \\
\rowcolor{pcpurple}
+ \ours{} & \textbf{93.8} & \underline{83.5} & \underline{72.8} & \underline{62.2} & 53.7 & \underline{3.660} & 1.20$\times$ & \textbf{73.53} & 83.1 \\
\bottomrule
\end{tabular}
\end{table}
\vspace{-2mm}

\paragraph{Performance on diverse benchmarks.}
Tables~\ref{tab:performance-summary} and~\ref{tab:simpler-cogact} compare ProgPrune with the dense policy and representative baselines across diverse benchmarks, including LIBERO, SimplerEnv, and CALVIN.
Generally, ProgPrune achieves 1.20--1.44$\times$  speedups relative to the dense policy (i.e., OpenVLA-OFT and CogACT) with competitive task performance, demostrating better performance--efficiency trade-offs.
Compared with VLA-ADP, it improves average task performance at lower
FLOPs on LIBERO, CALVIN, and Bridge/WidowX. These joint gains show that
the improved task performance is achieved with less LLM computation,
supporting a better performance--efficiency trade-off than motion-aware
pruning with full-instruction guidance. Measured decoder-prefill speedups
of 1.15--1.27$\times$ further demonstrate lower decoder latency across
these policies, supporting applicability across distinct VLA architectures
and action decoders.

\paragraph{Performance on long-horizon tasks.}
As shown in Table~\ref{tab:performance-summary}, ProgPrune achieves notable performance gains on long-horizon tasks, e.g., LIBERO-Long and CALVIN.
On LIBERO-Long, \method{} achieves
94.2\% success rate, matching Dense and exceeding VLA-ADP's 91.2\%, while
the aggregate LIBERO analytical speedup is 1.39$\times$. The improvement
over ADP is largest on Long among the four LIBERO suites, consistent with
the benefit of updating retention priorities as execution moves between
subtasks. On CALVIN's chains of evaluator-provided atomic instructions,
\method{} achieves 1.20$\times$ analytical speedup with the highest
average completed sequence length among the evaluated accelerated
policies (3.660), compared with 3.576 for ADP and 3.678 for Dense. 
These results suggest that explicit progress modeling is particularly beneficial for long-horizon manipulation, where visual-token retention must adapt to the changing requirements of successive subtasks.
We also evaluate ProgPrune on an additional long-horizon benchmark, RoboCasa365~\citep{nasiriany2026robocasa365}, and report results in Appendix~\ref{app:additional-benchmarks}.

\begin{table}[!t]
\vspace{-3mm}
\caption{\textbf{SimplerEnv results on Bridge/WidowX and Google Robot VM.}
Avg. SR denotes unweighted mean over task success rates. Speedup/FLOPs use
dense-relative analytical LLM compute; latency is decoder-prefill CUDA time.
$\dagger$: SR from \citet[v3, Table~6]{wang2025specprune}; other rows are local
evaluations.
\textbf{Bold}/\underline{underlined} mark best/second-best per panel, including ties.}
\label{tab:simpler-cogact}
\centering
\fontsize{8.5}{8.9}\selectfont
\setlength{\tabcolsep}{1.5pt}
\renewcommand{\arraystretch}{1.00}
\setlength{\aboverulesep}{1.2pt}
\setlength{\belowrulesep}{1.2pt}
\begin{tabular}{lcccccccc}
\toprule
Bridge/WidowX & \multicolumn{4}{c}{Success Rate (\%)\,$\uparrow$} & \multirow{2}{*}{Speedup\,$\uparrow$} & \multirow{2}{*}{\shortstack{Latency\\[-1.5pt](ms)\,$\downarrow$}} & Avg. SR\,$\uparrow$ & FLOPs\,$\downarrow$ \\
\cmidrule(lr){2-5}
Method & PutCarrot & PutSpoon & StackCube & PutEggplant & & & (\%) & (\%) \\
\midrule
OpenVLA-OFT & 33.3 & 41.7 & 4.2 & \textbf{95.8} & 1.00$\times$ & 75.07 & \underline{43.8} & 100.0 \\
+ FastV & 37.5 & \textbf{50.0} & \textbf{12.5} & 54.2 & \textbf{1.53}$\times$ & \textbf{57.86} & 38.5 & \textbf{65.3} \\
+ VLA-Cache & \textbf{45.8} & \underline{45.8} & \underline{8.3} & 62.5 & 1.12$\times$ & 97.77 & 40.6 & 89.6 \\
+ VLA-ADP & \underline{41.7} & 41.7 & 4.2 & \underline{66.7} & 1.21$\times$ & 66.64 & 38.5 & 83.0 \\
\rowcolor{pcpurple}
+ \ours{} & 37.5 & \textbf{50.0} & \textbf{12.5} & \textbf{95.8} & \underline{1.32}$\times$ & \underline{64.54} & \textbf{49.0} & \underline{76.0} \\
\midrule
Google Robot VM & \multicolumn{4}{c}{Success Rate (\%)\,$\uparrow$} & \multirow{2}{*}{Speedup\,$\uparrow$} & \multirow{2}{*}{\shortstack{Latency\\[-1.5pt](ms)\,$\downarrow$}} & Avg. SR\,$\uparrow$ & FLOPs\,$\downarrow$ \\
\cmidrule(lr){2-5}
Method & PickCan & MoveNear & Drawer & DrawerApple & & & (\%) & (\%) \\
\midrule
CogACT & 92.0 & \textbf{86.7} & \underline{72.2} & \textbf{52.8} & \underline{1.00}$\times$ & \underline{64.07} & \textbf{75.9} & \underline{100.0} \\
+ FastV$^{\dagger}$ & \underline{92.6} & 81.4 & 69.8 & \underline{52.4} & \multicolumn{1}{c}{--} & \multicolumn{1}{c}{--} & 74.1 & \multicolumn{1}{c}{--} \\
+ VLA-Cache$^{\dagger}$ & 92.0 & 83.3 & 70.5 & 51.6 & \multicolumn{1}{c}{--} & \multicolumn{1}{c}{--} & \underline{74.4} & \multicolumn{1}{c}{--} \\
+ SpecPrune-VLA$^{\dagger}$ & 91.3 & 83.8 & 71.6 & 50.2 & \multicolumn{1}{c}{--} & \multicolumn{1}{c}{--} & 74.2 & \multicolumn{1}{c}{--} \\
\rowcolor{pcpurple}
+ \ours{} & \textbf{93.7} & \underline{85.8} & \textbf{72.7} & 45.4 & \textbf{1.44}$\times$ & \textbf{50.33} & \underline{74.4} & \textbf{69.2} \\
\bottomrule
\end{tabular}
\vspace{-4mm}
\end{table}

\begin{figure}[t]
  \centering
  \includegraphics[width=\linewidth]{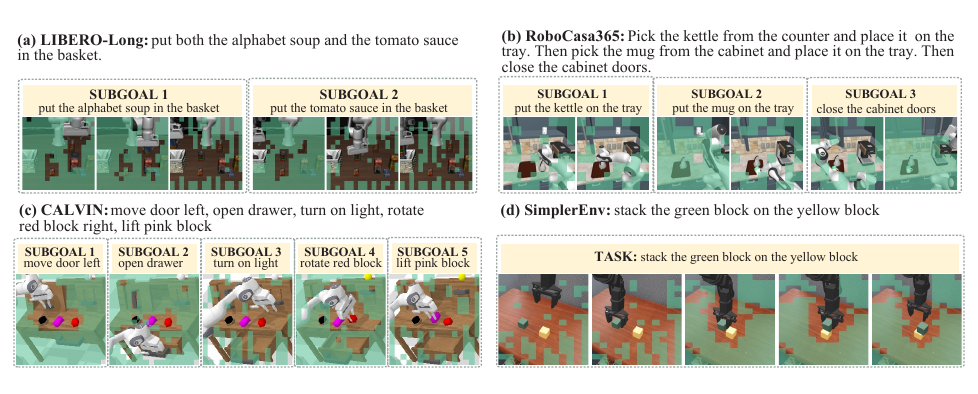}
  \vspace{-8mm}
  \caption{Progress-conditioned visual-token retention over four complete,
  successful rollouts spanning LIBERO-Long, RoboCasa365, CALVIN, and
  SimplerEnv.  Mint cells are masked patches; dashed groups separate active
  subtasks.  RoboCasa365 contains
  three subgoals, CALVIN contains five atomic transitions, and SimplerEnv is
  the single-task control.}
  \label{fig:progress-token-visualization}
  \vspace{-4mm}
\end{figure}

\paragraph{Qualitative Analysis.}
Figure~\ref{fig:progress-token-visualization} illustrates the visual token retention behavior of our method. Retained regions follow the transition
from soup to tomato sauce in LIBERO-Long and from object placement to
cabinet closure in RoboCasa365. The instruction remains unchanged, but
the visual evidence needed for ongoing manipulation changes. These examples
illustrate how progress conditioning directs retention toward current visual
requirements within the overall task. 

\subsection{Ablation Studies and Analysis}

\definecolor{groupbg}{HTML}{EEF1F5}

\begin{wraptable}{R}{0.55\textwidth}
    \centering
    \vspace{-3mm}
    \caption{\textbf{Controlled component ablations on LIBERO.}
    Each block varies one factor with others fixed. Results average four suites
    of 500 episodes each; bold marks the best success rates per block.}
    \label{tab:component_ablation}

    \fontsize{9}{9.4}\selectfont
    \setlength{\tabcolsep}{1.6945pt}
    \renewcommand{\arraystretch}{1.00}
    \setlength{\aboverulesep}{1.2pt}
    \setlength{\belowrulesep}{1.2pt}

        \begin{tabular}{lccc}
            \toprule
            \multirow{2}{*}{Variant}
            & Long SR\,$\uparrow$
            & Avg. SR\,$\uparrow$
            & \multirow{2}{*}{Speedup\,$\uparrow$} \\
            & (\%) & (\%) & \\
            \midrule

            \rowcolor{groupbg}
            \multicolumn{4}{l}{
                \textbf{Progress conditioning}
            } \\

            Full instruction
            & 92.0
            & 96.65
            & 1.393$\times$ \\

            Active instruction
            & 92.6
            & 96.90
            & 1.394$\times$ \\

            Active + full instruction
            & \textbf{94.2}
            & \textbf{97.15}
            & 1.393$\times$ \\

            \addlinespace[2pt]

            \rowcolor{groupbg}
            \multicolumn{4}{l}{
                \textbf{Pruning schedule}
                \enspace (Progress + Fresh-QK fixed)
            } \\

            Deep coarse only
            & 91.0
            & 96.55
            & 1.244$\times$ \\

            + Delayed delicate
            & \textbf{94.2}
            & \textbf{97.15}
            & 1.393$\times$ \\

            \addlinespace[2pt]

            \rowcolor{groupbg}
            \multicolumn{4}{l}{
                \textbf{Layer-wise scoring}
                \enspace (final schedule)
            } \\

            Replayed entry-QK
            & 91.0
            & 96.50
            & 1.393$\times$ \\

            \rowcolor{pcpurple}
            \textbf{Fresh-QK (\method{})}
            & \textbf{94.2}
            & \textbf{97.15}
            & 1.393$\times$ \\

            \bottomrule
        \end{tabular}

    \vspace{-8mm}
\end{wraptable}

\paragraph{Effect of progress and global context.}
Table~\ref{tab:component_ablation} compares guidance strategies under the
same pruning schedule. Combining active-context and full-instruction guidance
achieves 94.2\% on Long, versus 92.0\% with full-instruction-only and
92.6\% with active-only guidance. The gain over full-instruction scoring
supports adapting retention priorities to task progress, while the gain over
active-only scoring supports retaining a global reserve.

\vspace{-2mm}

\paragraph{Effect of the pruning schedule.}
We investigate different pruning schedules and report the results in Table~\ref{tab:component_ablation}.
As shown in the table, adding the delayed coverage branch
with progress guidance and Fresh-QK fixed raises Long success from
91.0\% to 94.2\% and analytical speedup from 1.244$\times$ to 1.393$\times$, highlighting the benefit of adaptive
pruning schedules.

\paragraph{Effect of Fresh-QK.}
Table~\ref{tab:component_ablation} compares Fresh-QK with entry-layer
Q/K replay under the same token budgets. Fresh-QK improves Long success
from 91.0\% to 94.2\%, while both variants achieve a 1.393$\times$
analytical speedup. These results demonstrate the benefit of refreshing relevance at
successive pruning layers.

\begin{figure*}[!t]
  \centering
  \begin{minipage}[t]{0.49\textwidth}
    \vspace{0pt}
    \centering
    \includegraphics[width=\linewidth,height=0.55\linewidth]{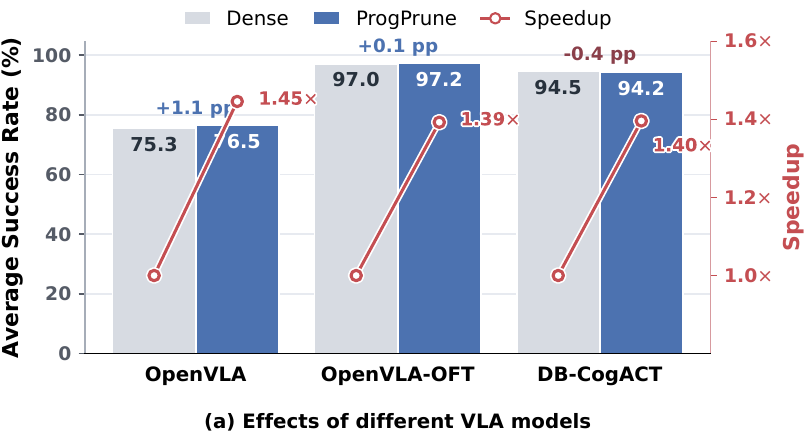}
  \end{minipage}\hfill
  \begin{minipage}[t]{0.49\textwidth}
    \vspace{0pt}
    \centering
    \includegraphics[width=\linewidth,height=0.55\linewidth]{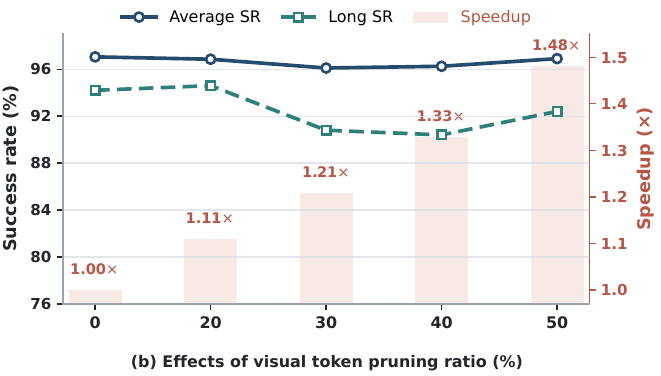}
  \end{minipage}
  \caption{\textbf{VLA backbone transfer and pruning-ratio analysis.}
  \textbf{(a)} Average success rates and analytical speedups across VLA backbones;
  pp denotes percentage points.
  \textbf{(b)} Success rates and speedups at different visual-token
  pruning ratios.}
  \label{fig:libero-backbone-ablation}
  \label{fig:budget-tradeoff}
\end{figure*}

\paragraph{Effect of the VLA backbone.}
In Figure~\ref{fig:libero-backbone-ablation} (a), we analyze the generalization of our method across different VLA backbones, including  OpenVLA, OpenVLA-OFT, and DB-CogACT. 
Our method achieves consistent 1.39--1.45$\times$ speedups across these backbones.
Notably, our pruned models even improve success rates on OpenVLA and OpenVLA-OFT with faster inference, demonstrating the plug-and-play design across
distinct VLA backbones and action decoders.

\paragraph{Effect of the pruning ratio.}
Figure~\ref{fig:budget-tradeoff} (b) investigates the effects of different
visual-token pruning ratios. Increasing the pruning ratio from 20\% to 50\%
raises speedup from 1.11$\times$ to 1.48$\times$, while average success
remains between 96.10\% and 96.90\%. Among the tested pruned settings,
50\% achieves the highest average success (96.90\%), with 92.40\%
success on Long.

\paragraph{Limitations.}
Despite its promising performance in aforementioned benchmarks, \method{} has two limitations.
First, limited access to robotic hardware has restricted our experiments to
simulation, and the effectiveness of \method{} on physical robots remains to be validated.
Second, its rule-based instruction parser and progress tracker may require
further adaptation to handle diverse language inputs and noisy real-world feedback.
Future work will focus on evaluating \method{} on physical robots and improving
the robustness of instruction parsing and progress tracking.

\vspace{-4mm}

\section{Conclusion}

We presented \method{}, a training-free method that aligns visual-token
pruning with task progress in VLA models. Using execution feedback to track
the active subtask and its execution phase, \method{} prioritizes the
corresponding visual evidence while preserving global task context through
full-instruction guidance. Fresh-QK refreshes these relevance estimates at
successive pruning layers as decoder representations evolve, without
additional forward passes. Experiments on LIBERO, SimplerEnv, and CALVIN
with multiple VLA architectures demonstrate competitive task performance
at 1.20--1.44$\times$ speedups over dense inference.
On long-horizon tasks, \method{} matches the dense policy's success rate
on LIBERO-Long and achieves the highest average completed sequence length
among the evaluated accelerated policies on CALVIN. Accounting for task
progress allows visual computation to follow the changing needs of manipulation.

\label{paper-main-end}

\section*{AI Use Disclosure}
The authors used generative AI tools to assist with language editing,
manuscript organization, and consistency checking. All technical claims,
methodological choices, code, experimental protocols, numerical results,
citations, figures, and final text were reviewed and verified by the authors,
who take full responsibility for the submitted work.

\clearpage
\appendix
\raggedbottom
\setlength{\intextsep}{9pt plus 1pt minus 1pt}
\setlength{\floatsep}{9pt plus 1pt minus 1pt}
\setlength{\textfloatsep}{11pt plus 1pt minus 1pt}
\newcommand{\apptablefont}{%
  \centering\fontsize{9}{10.2}\selectfont
  \setlength{\tabcolsep}{2.5pt}%
  \renewcommand{\arraystretch}{1.0}%
  \setlength{\aboverulesep}{1.8pt}%
  \setlength{\belowrulesep}{1.8pt}%
}
\newsavebox{\apptablebox}
\newcommand{\fitapptable}[3]{%
  \setlength{\tabcolsep}{0pt}%
  \sbox{\apptablebox}{\begin{tabular}{#1}#3\end{tabular}}%
  \setlength{\tabcolsep}{\dimexpr(\linewidth-\wd\apptablebox)/\numexpr2*#2\relax\relax}%
  \begin{tabular}{#1}#3\end{tabular}%
}

\section{Evaluation Protocols}
\label{app:protocols}

\paragraph{Policy-specific inference settings.}
Table~\ref{tab:protocol-contracts} summarizes the main evaluation protocols.
\method{} preserves each checkpoint's processor, action head, decoding
procedure, and action-chunk semantics. Dense and pruned policies use the same
observation interface and evaluator within each protocol.

\begin{table}[H]
\caption{\textbf{Evaluation protocols.} LIBERO uses suite-specific checkpoints. Each CALVIN chain contains five tasks. Google Robot evaluates PickCan, MoveNear, Drawer, and DrawerApple on 300, 240, 216, and 108 episodes, respectively.}
\label{tab:protocol-contracts}
\apptablefont
\setlength{\tabcolsep}{3pt}
\begin{tabular}{@{}L{65pt}L{72pt}L{58pt}L{\dimexpr\linewidth-213pt\relax}@{}}
\toprule
Benchmark & Policy & Episodes & Preserved inference settings \\
\midrule

LIBERO & OpenVLA-OFT & $4\times500$ & Two views and proprioception; L1 head; $8\times7$ action chunk; pre-alignment query; action-span offset $+1$. \\[3pt]
SimplerEnv\newline Bridge & OpenVLA-OFT Bridge & $4\times24$ & Proprioception-aware aligned query; native action head and chunk; no $+1$ action-span offset. \\[3pt]
SimplerEnv\newline Google Robot & CogACT-Base & 864 & One view; 256 visual tokens; Llama2-7B VLM; native 89M DiT expert; CFG 1.5; 10-step DDIM. \\[3pt]
CALVIN & RLinf OpenVLA-OFT SFT & 1,000 chains & RLinf processor; left padding; STOP removal; logit shift $-1$; action-placeholder decoding; atomic-task reset. \\
\bottomrule
\end{tabular}
\end{table}

\paragraph{Information available to the tracker.}
The tracker uses instruction text, executed actions, and available gripper
and end-effector feedback. The parser, transition rules, and default settings
are detailed in Appendix~\ref{app:implementation}.

\subsection{Matched Action-Call Latency}
\label{app:wall-clock}

Table~\ref{tab:appendix-wall-clock} reports same-GPU matched Dense/\method{}
complete action-call measurements under the corresponding native inference
settings. Timers cover policy-side action prediction and exclude environment
execution; protocol-specific preprocessing, vision, and action decoding remain
inside the measured call where applicable. Absolute latencies are comparable
only within a protocol. All seven protocols use an RTX A6000. The two routed
protocols use forced-branch measurements weighted by query counts from the
evaluation runs. Bridge uses counterbalanced Dense--\method{}/\method{}--Dense
repeats.

\begin{table}[H]
\caption{\textbf{Matched action-call latency.} Measurements compare Dense and \method{} on the same GPU within each protocol.}
\label{tab:appendix-wall-clock}
\apptablefont

\fitapptable{lrrrr}{5}{
\toprule
\multirow{2}{*}{Protocol} & \multicolumn{2}{c}{Latency (ms) $\downarrow$} & \multicolumn{2}{c}{Speedup $\uparrow$} \\
\cmidrule(lr){2-3}\cmidrule(lr){4-5}
 & Dense & \method{} & Analytical & Measured \\
\midrule
OpenVLA-OFT / LIBERO & 135.59 & 125.85 & 1.39$\times$ & 1.08$\times$ \\
OpenVLA / LIBERO & 265.86 & 237.66 & 1.45$\times$ & 1.12$\times$ \\
DB-CogACT / LIBERO & 153.13 & 139.54 & 1.40$\times$ & 1.10$\times$ \\
RoboCasa365 & 304.30 & 304.50 & 1.35$\times$ & 1.00$\times$ \\
OpenVLA-OFT / CALVIN & 104.11 & 95.77 & 1.20$\times$ & 1.09$\times$ \\
OpenVLA-OFT / Bridge & 112.32 & 108.51 & 1.32$\times$ & 1.04$\times$ \\
CogACT / Google Robot & 183.88 & 155.21 & 1.44$\times$ & 1.18$\times$ \\
\bottomrule
}
\end{table}

RoboCasa365 uses the configuration with the placement--action context rule
disabled, weighted by 119,514 coarse and 104,403 coverage queries.
\FloatBarrier

\clearpage
\subsection{Policy-Visible Subgoal-Switching Evaluation}
\label{app:subgoal-switching}

\begin{figure}[H]
  \centering
  \includegraphics[width=\linewidth]{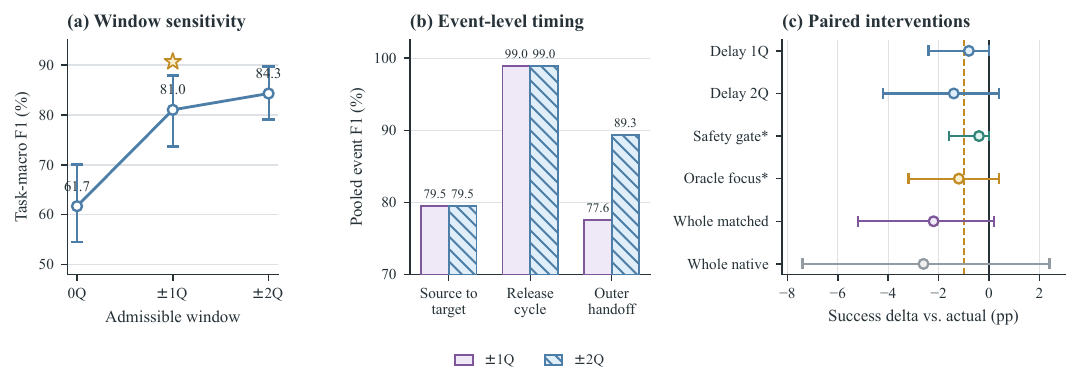}
  \caption{\textbf{Subgoal switching on LIBERO-Long.}
  \textbf{(a)} Task-macro F1 with a tolerance of 0, 1, or 2 policy queries.
  \textbf{(b)} F1 by transition type.
  \textbf{(c)} Change in task success after modifying the published focus.
  Error bars show bootstrap intervals; the dashed line marks a one-point
  decrease in success. The gold star marks the primary $\pm1$Q window;
  asterisks identify interventions that use simulator state.}
  \label{fig:subgoal-switch-measurement}
\end{figure}

\paragraph{Switching performance.}
\method{} obtains 81.04\% task-macro F1 with a tolerance of one policy query
($\pm1$Q). Exact-query matching gives 61.71\%, and extending the window to
$\pm2$Q gives 84.31\%. Most of this timing sensitivity comes from transitions
between subtasks: \textsc{Outer-Handoff} F1 increases from 77.60\% to 89.31\%
between $\pm1$Q and $\pm2$Q. Within a subtask, \textsc{Source-to-Target} and
\textsc{Release-Cycle} reach 79.54\% and 98.97\% at $\pm1$Q, respectively.
Pooled precision and recall are 86.92\% and 73.72\%.

\paragraph{Effect on task success.}
Delaying focus by two queries reduces success from 94.2\% to 92.8\%; using
the full instruction throughout gives 92.0\% under the same configured token
schedule (Table~\ref{tab:switch-interventions}). Oracle focus improves
switching F1 to 89.50\%, but task success falls to 93.0\%. Closer agreement
with the reference events therefore does not necessarily improve control.

\begin{table}[H]
\caption{\textbf{Paired focus interventions on LIBERO-Long.} Success uses all
500 episodes; F1 uses the nine progress-enabled tasks. $\Delta$ is the change
in success in percentage points. G/L counts episodes gained/lost relative
to the baseline. Starred arms use current simulator state.}
\label{tab:switch-interventions}
\apptablefont
\fitapptable{lrrrrrr}{7}{
\toprule
Focus & Success & F1 (\%) & $\Delta$ & Interval & G/L & $p$ \\
\midrule
\method{} & 471/500 & 81.04 & --- & --- & --- & --- \\
Delay 1Q & 467/500 & 74.17 & $-0.8$ & $[-2.4,\phantom{+}0.0]$ & 0/4 & 0.125 \\
Delay 2Q & 464/500 & 14.56 & $-1.4$ & $[-4.2,+0.4]$ & 1/8 & 0.039 \\
Safety gate$^*$ & 469/500 & 88.73 & $-0.4$ & $[-1.6,\phantom{+}0.0]$ & 0/2 & 0.500 \\
Oracle focus$^*$ & 465/500 & 89.50 & $-1.2$ & $[-3.2,+0.4]$ & 2/8 & 0.109 \\
Whole matched & 460/500 & 0.00 & $-2.2$ & $[-5.2,+0.2]$ & 7/18 & 0.043 \\
Whole native & 458/500 & 0.00 & $-2.6$ & $[-7.4,+2.4]$ & 18/31 & 0.085 \\
\bottomrule
}
\end{table}

\clearpage
\paragraph{Reference events and evaluation set.}
We evaluate switching on the nine LIBERO-Long tasks for which the parser
enables progress tracking, covering 450 episodes. The remaining task,
``turn on the stove and put the moka pot on it,'' uses \textsc{Whole}; all
500 episodes contribute to task success. Simulator object-grasp states and
task predicates define three reference events: grasping the intended source
object (\textsc{Source-to-Target}), completing an intermediate placement and
release (\textsc{Release-Cycle}), and completing the required cycles before
advancing to another subtask (\textsc{Outer-Handoff}). Grasp, predicate, and
release conditions each use a two-control-step stability check. Terminal
\textsc{Complete} events are excluded. These simulator signals are used by
the evaluator and the two oracle interventions, and are unavailable to the
standard tracker.

\paragraph{Query-level matching.}
A reference event is assigned to the first policy query at or after its stability
check is satisfied. Predicted events are extracted from the focus actually
used in successive policy queries. We align the two event sequences within
each episode using monotonic one-to-one matching, first maximizing the number
of compatible pairs and then minimizing their total absolute query distance.
Compatibility requires the same event type and subtask index, and the same
object when both object identities are available. This alignment is fixed
across tolerance windows. A pair counts as a true positive if its query
distance is within the window and the prediction has neither a wrong-object
nor an empty-grasp flag. Each rejected pair contributes one false positive
and one false negative; unmatched predictions and reference events contribute
one false positive and one false negative, respectively.

One query generates up to eight open-loop actions. The primary $\pm1$Q window
allows a transition in the chunk where the physical event stabilizes, or one
query later. This window and the matching rules were fixed before the formal
reanalysis. We also check whether an early transition's physical prerequisite
is met by the end of the first chunk generated under its new focus. All 116
accepted one-query-early transitions meet this additional check. This check
is reported separately from the windowed F1 calculation.

\paragraph{Aggregation and error counts.}
For each task, we pool true positives, false positives, and false negatives
across its 50 episodes and compute
\(F_1=2\mathrm{TP}/(2\mathrm{TP}+\mathrm{FP}+\mathrm{FN})\).
Task-macro F1 is the unweighted mean over the nine tasks; event-type F1 pools
counts across those tasks. At $\pm1$Q, the pooled counts are 937 true positives,
141 false positives, and 334 false negatives. Of 1,078 predictions, 40 have no
compatible reference event and 31 aligned predictions have a wrong-object or
empty-grasp flag, giving 6.59\% unsafe or spurious predictions. Separately,
233 of 1,271 reference events have no aligned prediction (18.33\%). The latter
counts unmatched events only; the F1 false-negative count also includes
rejected pairs. Wrong-object and empty-grasp flags occur in 7 and 52
predictions, respectively. A further 59 transitions occur at least two queries
early and 11 at least two queries late, but eventually match a reference event.

\paragraph{Intervention protocol.}
All arms use the same 50 initial states per task and seed 7. \emph{Delay 1Q/2Q}
postpones publication of the tracker's focus without changing its internal
updates. \emph{Safety gate} publishes a transition only after its current
object-grasp or predicate-and-release condition is met. \emph{Oracle focus}
constructs focus from these current simulator states, without future
information. \emph{Whole matched} uses full-instruction scoring with the
baseline entry-budget rule and layer schedule; \emph{Whole native} instead
uses the fallback entry ratio of 0.90. Both retain action-based routing, so
their realized query schedules can differ as their trajectories diverge.
The baseline is reused after checking identical action hashes and outcomes
on two episodes per task. Each intervention runs the 450 progress-enabled
episodes; the 50 \textsc{Whole} episodes are reused after an equivalent
no-change check on two episodes per arm.

\paragraph{Statistical analysis.}
We form 95\% intervals from 2,000 bootstrap replicates, resampling tasks and
then episodes within each sampled task. Intervention differences preserve
episode pairs. The interval for the primary F1 is $[73.69,87.90]$.
Table~\ref{tab:switch-interventions} also gives two-sided exact McNemar tests
on pooled episode pairs, with unadjusted $p$-values for the six exploratory
comparisons. These tests use discordant episode outcomes, whereas the
bootstrap also reflects variation across tasks; their conclusions can differ.
Although Delay 2Q and Whole matched give $p<0.05$, both bootstrap intervals
include zero. No intervention establishes non-inferiority at the one-point
margin in Figure~\ref{fig:subgoal-switch-measurement}: every lower bound is
below $-1$ percentage point.
\FloatBarrier

\clearpage
\subsection{Parser and Tracker Implementation}
\label{app:implementation}

\paragraph{Instruction parsing.}
The parser uses deterministic verb and phrase rules. It scans the instruction
in order, merges an acquisition clause with its following placement clause,
and records character spans for the source, target, and relational context.
Pronouns inherit the preceding subtask's target or noun context. Explicit
multiplicity determines the cycle count: ``both'' gives two cycles, supported
number words and digits give their stated count, and a source joined by
``and'' with a target containing ``them'' gives two cycles. Repeated ``one''
references are counted individually; otherwise the count defaults to one.
Separate phrase rules reject unordered collection and unspecified-instance
stacking instructions.

Progress tracking is enabled when every parsed subtask is structured and each
nonterminal boundary has a known release count. A single subtask must be a
pick-and-place operation with distinct, nonempty source and target spans.
A nonterminal action such as opening a drawer or turning on a stove causes
the whole instruction to use \textsc{Whole}, since motion alone does not
establish the action's completion. A final action can follow a completed
placement and remains the active subtask until the instruction ends.
Table~\ref{tab:parser-examples} gives representative outputs.

\begin{table}[H]
\caption{\textbf{Parser examples.} Cycle counts refer to completed grasp--release cycles.}
\label{tab:parser-examples}
\apptablefont
\begin{tabular}{@{}L{0.49\linewidth}L{0.48\linewidth}@{}}
\toprule
Instruction & Parse \\
\midrule
Pick up the book and place it in the caddy. & One pick-and-place subtask; source: book; target: caddy; one cycle. \\[3pt]
Put both moka pots on the stove. & One pick-and-place subtask; source: moka pots; target: stove; two cycles. \\[3pt]
Open the top drawer and put the bowl inside. & \textsc{Whole}: the intermediate opening action has no observable release-based boundary. \\[3pt]
Sort the objects into their containers. & \textsc{Whole}: object order and cycle count are unspecified. \\
\bottomrule
\end{tabular}
\end{table}

\paragraph{Execution feedback.}
The tracker updates after each executed control step. Gripper commands are
binarized by sign and debounced over two consecutive updates. The first stable
command establishes the open reference; a change away from it starts a grasp
check, and a return marks release. With gripper-width feedback, the grasp
check waits for two consecutive width changes of at most $5\times10^{-4}$,
then accepts the grasp if the width exceeds $2\times10^{-3}$. A smaller width
is treated as an empty grasp. These thresholds use the adapter's gripper
signal; in LIBERO it is the summed absolute finger-joint position. If width
is unavailable, the implementation accepts the debounced close command as
grasp evidence. The transition rules are listed in
Table~\ref{tab:tracker-transitions}.

\begin{table}[H]
\caption{\textbf{Tracker transitions for pick-and-place subtasks.} $C_p$ is the parsed cycle count.}
\label{tab:tracker-transitions}
\apptablefont
\begin{tabular}{@{}L{0.14\linewidth}L{0.43\linewidth}L{0.39\linewidth}@{}}
\toprule
Phase & Evidence & Update \\
\midrule
\textsc{Source} & Grasp accepted after the width check, or debounced close when width is absent & Set grasp-valid flag; enter \textsc{Target}. \\[3pt]
\textsc{Source} & Empty grasp, pending check, or release without a valid grasp & Keep the current cycle and subtask. \\[3pt]
\textsc{Target} & Debounced release after a valid grasp & Increment $c$; clear grasp-valid flag. \\[3pt]
After release & $c<C_p$ & Return to \textsc{Source}. \\[3pt]
After release & $c=C_p$ and another subtask remains & Advance $p$; reset $c$; initialize the next phase. \\[3pt]
After release & $c=C_p$ at the last pick-and-place subtask & Enter absorbing \textsc{Complete}. \\
\bottomrule
\end{tabular}
\end{table}

\paragraph{Action events and instruction boundaries.}
For action subtasks, the motion score is the larger of the non-gripper action
norm and end-effector displacement since the preceding update. The event
detector requires a minimum age of six updates, four active updates at or above
0.02, and three settling updates below this threshold. A debounced close
command is also required except for push, press, and start actions.
Final action and continuous subtasks retain their context after settling.

\paragraph{Instruction spans and entry budgets.}
The default focus combines the current phase's source or target spans, its
relational context, and the full preceding subtask. Relative
placements in a later subtask and placement--action sequences use joint
source--target context, retaining target context after completion. The
placement--action rule is disabled in the RoboCasa365 configuration.
Character-span overlap selects instruction tokens, as in
Equation~\ref{eq:text_context}; an empty alignment uses all instruction tokens.
The coarse branch retains 60\% of visual tokens at entry, increased to 75\%
for a reliable single-cycle instruction and 90\% for \textsc{Whole}.

\paragraph{Branch selection.}
On LIBERO, let $d_t$ be the norm of the net end-effector displacement within
each executed action chunk. The
next query uses the coverage branch when $d_t$ is smaller
than both of the preceding two displacements, and the coarse branch otherwise.
Coverage is used until three displacement measurements are available. A
fourth consecutive coarse query is replaced by a coverage query. This router
and the tracker share execution feedback but maintain separate states.
Table~\ref{tab:implementation-schedule} lists the token schedule for
OpenVLA-OFT on LIBERO.

\begin{table}[H]
\caption{\textbf{LIBERO OpenVLA-OFT pruning settings.} Ratios use the original
visual-token count. Decoder layers are zero-indexed; later pruning occurs
after the indicated layer. Integer budgets are rounded and capped by the
available tokens in each view.}
\label{tab:implementation-schedule}
\apptablefont
\begin{tabular}{@{}L{0.39\linewidth}L{0.28\linewidth}L{0.29\linewidth}@{}}
\toprule
Setting & Coarse branch & Coverage branch \\
\midrule
Entry QK projection & L0 & --- \\
Entry retention & 0.60 / 0.75 / 0.90 & 1.00 \\
Later pruning layer & L12 & L8 \\
Later retention & 0.30 & 0.75 \\
Spatial-core fraction of later budget & 0 & 0.50 \\
Active/global split outside core & 90:10 & 90:10 \\
Scene/wrist budget split & 40:60 & 40:60 \\
Maximum consecutive coarse queries & \multicolumn{2}{l}{3; followed by a coverage query} \\
\bottomrule
\end{tabular}
\end{table}

\paragraph{Spatial core and relevance selection.}
The coverage branch allocates half of each view's retained budget to a fixed
spatial core. Surviving patches are sorted by their original raster index,
and core indices are obtained by rounding equally spaced positions between
the first and last patch; a one-token core uses the middle patch. The
remaining budget is filled by Fresh-QK, assigning 90\% to active-context
scores and the rest to full-instruction scores among unselected tokens.
The coarse branch applies this 90:10 rule to its entire budget. Selection
removes duplicates and restores the original sequence order. The procedure
below summarizes one policy query.

\medskip
\noindent\begin{minipage}{\linewidth}
\hrule\vspace{4pt}
\textbf{Algorithm 1: Progress-conditioned query on LIBERO/OpenVLA-OFT}
\vspace{3pt}\hrule\vspace{3pt}
\smallskip
\begin{tabular}{@{}r@{\quad}l@{}}
1 & \textbf{Input:} instruction $u$, observations $o$, frozen policy $\pi$. \\
2 & $\mathcal G\gets\mathrm{Parse}(u)$; initialize $z=(p,\phi,c)$ and routing history. \\
3 & \textbf{while} the instruction is active \textbf{do} \\
4 & \quad $\mathcal J_{\rm act}\gets\mathrm{AlignSpans}(z,\mathcal G,u)$;
     $b\gets\mathrm{Route}(\text{history})$. \\
5 & \quad \textbf{if} three consecutive queries were coarse,
     set $b\gets\mathrm{coverage}$. \\
6 & \quad $H\gets\mathrm{Embed}(o,u)$;
     $N_0\gets$ original visual-token count. \\
7 & \quad \textbf{if} $b=\mathrm{coarse}$,
     prune at entry using L0 QK scores and $K_0(\mathcal G)$. \\
8 & \quad \textbf{for} each decoder layer $\ell$ \textbf{do} \\
9 & \qquad Run layer $\ell$. \\
10 & \qquad \textbf{if} $(b,\ell)\in\{(\mathrm{coarse},12),(\mathrm{coverage},8)\}$,
      \textbf{then} \\
11 & \qquad\quad Use that forward pass's QK for Fresh-QK; select $K_\ell$ from
      Table~\ref{tab:implementation-schedule}. \\
12 & \qquad\quad Include the spatial core if $b=\mathrm{coverage}$;
      gather tokens in order. \\
13 & \quad $A\gets\mathrm{ActionHead}(H)$. \\
14 & \quad \textbf{for} each action $a\in A$, execute $a$;
      update $z\gets\mathcal T(z,e(a);\mathcal G)$. \\
15 & \quad Append the completed chunk's net displacement to routing history. \\
\end{tabular}
\vspace{2pt}\hrule
\end{minipage}

\clearpage
\paragraph{Benchmark adapters.}
The adapters supply executed gripper commands and available gripper and
end-effector feedback; rewards and simulator success predicates are not
tracker inputs. Bridge reads gripper and end-effector values from its native
proprioceptive vector, while Google Robot uses gripper opening and TCP
position. Single-view policies assign the full visual budget to that view.
RoboCasa365 splits it 20:20:60 across the left workspace, right workspace,
and wrist views, and maps L8/L12 to L9/L14 in its Qwen backbone by relative
depth. CALVIN evaluates five-task chains by supplying the policy with one
atomic-task instruction at a time. The evaluator provides the subtask
boundaries and issues the next instruction after the current task succeeds.
\method{} retains routing history across the chain and resets the tracker
at each new instruction.

\paragraph{Progress coverage.}
Table~\ref{tab:progress-coverage} reports where parsing enables the tracker.
LIBERO enables progress for 35 of 40 instructions: all Spatial and Object
tasks, six Goal tasks, and nine Long tasks. CALVIN uses the evaluator's
subtask decomposition. Its \textsc{Whole} queries score the full current
atomic-task instruction, and the context changes when the evaluator issues
the next subtask. RoboCasa365 uses progress context on 48.01\% of queries. Bridge and
Google Robot record entry budgets on coarse queries; their coverage is
reported over this subset.

\begin{table}[H]
\caption{\textbf{Progress-enabled and whole-instruction coverage.} Instruction
counts use the fixed parser; query counts use evaluation records. Coarse-query
rows classify the recorded 0.75/0.90 entry budgets as progress/\textsc{Whole}.
Coverage counts include states after a tracked cycle has completed.
CALVIN receives one atomic-task instruction at a time, so \textsc{Whole}
refers to the current subtask's full instruction.}
\label{tab:progress-coverage}
\apptablefont
\fitapptable{llrrr}{5}{
\toprule
Benchmark & Unit & Progress & Whole & Progress (\%) \\
\midrule
LIBERO & Instructions & 35 & 5 & 87.50 \\
SimplerEnv Bridge & Coarse queries & 585 & 0 & 100.00 \\
SimplerEnv Google & Coarse queries & 15,369 & 31,345 & 32.90 \\
CALVIN & All queries & 0 & 57,902 & 0.00 \\
RoboCasa365 & All queries & 107,510 & 116,407 & 48.01 \\
\bottomrule
}
\end{table}

\FloatBarrier
\clearpage

\section{Additional Benchmark Results}
\label{app:additional-benchmarks}

The following tables give results for additional policy backbones and
individual tasks. FLOPs denotes the fraction of dense analytical
language-backbone computation retained, and Speedup is its reciprocal.
Latency measures CUDA-synchronized decoder prefill on one RTX A6000,
following the VLA-Cache timing boundary; complete action-call measurements
are reported separately in Table~\ref{tab:appendix-wall-clock}. Bold entries
mark the best result in each comparison, and shaded rows mark \method{} or
the selected ablation setting.

\subsection{LIBERO Transfer Across Policy Backbones}
\begin{table}[H]
\caption{\textbf{LIBERO transfer across policy backbones.} Each suite contains 500 episodes. Avg. is both the suite average and the success rate over all 2,000 episodes. Bold values indicate the best result within each backbone.}
\label{tab:appendix-libero-transfer}
\apptablefont

\fitapptable{lrrrrrrrr}{9}{
\toprule
\multirow{2}{*}{Method} & \multicolumn{5}{c}{Success rate (\%) $\uparrow$} & \multirow{2}{*}{Speedup $\uparrow$} & \multirow{2}{*}{\shortstack{Latency\\(ms) $\downarrow$}} & \multirow{2}{*}{\shortstack{FLOPs\\(\%) $\downarrow$}} \\
\cmidrule(lr){2-6}
 & Spatial & Object & Goal & Long & Avg. &  &  & \\
\midrule
\multicolumn{9}{l}{\textbf{OpenVLA}} \\
Dense & 86.2 & 86.4 & 75.0 & \textbf{53.8} & 75.35 & 1.00$\times$ & 70.71 & 100.0 \\
\rowcolor{pcpurple}
\ours{} & \textbf{86.8} & \textbf{87.2} & \textbf{79.4} & 52.4 & \textbf{76.45} & \textbf{1.45}$\times$ & \textbf{51.30} & \textbf{69.1} \\
\midrule
\multicolumn{9}{l}{\textbf{DB-CogACT}} \\
Dense & \textbf{94.0} & \textbf{97.8} & \textbf{95.6} & \textbf{90.8} & \textbf{94.55} & 1.00$\times$ & 90.71 & 100.0 \\
\rowcolor{pcpurple}
\ours{} & 93.6 & 97.6 & 94.8 & 90.6 & 94.15 & \textbf{1.40}$\times$ & \textbf{77.51} & \textbf{71.6} \\
\bottomrule
}
\end{table}

On OpenVLA, successful episodes increase from $1507/2000$ to $1529/2000$;
the largest suite-level gain is on Goal (75.0\% to 79.4\%). The analytical
speedup is 1.45$\times$, with 69.1\% remaining FLOPs. On DB-CogACT, success decreases from
$1891/2000$ to $1883/2000$ (0.40 percentage points), with 71.6\% remaining
FLOPs and 1.40$\times$ speedup.

\subsection{RoboCasa365 Compositional Manipulation}
\begin{table}[H]
\caption{\textbf{RoboCasa365 results.} Overall success is weighted by the 2,500 evaluated episodes. FLOPs refers to the Qwen language backbone of the MiBoT policy. Bold marks the best value in each column.}
\label{tab:appendix-robocasa}
\apptablefont

\fitapptable{lrrrrrrr}{8}{
\toprule
\multirow{2}{*}{Method} & \multicolumn{3}{c}{Successes / episodes $\uparrow$} & \multirow{2}{*}{\shortstack{Overall\\(\%) $\uparrow$}} & \multirow{2}{*}{Speedup $\uparrow$} & \multirow{2}{*}{\shortstack{Latency\\(ms) $\downarrow$}} & \multirow{2}{*}{\shortstack{FLOPs\\(\%) $\downarrow$}} \\
\cmidrule(lr){2-4}
 & Atomic & Comp.-Seen & Comp.-Unseen &  &  &  & \\
\midrule
Dense & \textbf{717/900} & \textbf{469/800} & \textbf{257/800} & \textbf{57.72} & 1.00$\times$ & 62.35 & 100.0 \\
\rowcolor{pcpurple}
\ours{} & 710/900 & 371/800 & 198/800 & 51.16 & 1.35$\times$ & \textbf{59.08} & 73.9 \\
ADP & 699/900 & 367/800 & 195/800 & 50.44 & 1.26$\times$ & 62.12 & 79.4 \\
SpecPrune-VLA & 580/900 & 272/800 & 144/800 & 39.84 & \textbf{1.96}$\times$ & 105.89 & \textbf{51.1} \\
\bottomrule
}
\end{table}

\method{} achieves $1279/2500$ successes, compared with $1261/2500$ for ADP
and $1443/2500$ for Dense. This corresponds to a 0.72-point improvement over
ADP and a 6.56-point decrease from Dense. The analytical speedup is
1.35$\times$, compared with 1.26$\times$ for ADP and 1.96$\times$ for
SpecPrune-VLA.

\subsection{CALVIN Chain-Depth Results}
\label{app:calvin-details}
\begin{table}[H]
\caption{\textbf{CALVIN chain-depth results.} The Dense, ADP, and \method{} rows from Table~\ref{tab:performance-summary} are reproduced for reference. All methods use 1,000 five-task chains and the RLinf OpenVLA-OFT SFT checkpoint.}
\label{tab:appendix-calvin}
\apptablefont

\fitapptable{lrrrrrrrrr}{10}{
\toprule
\multirow{2}{*}{Method} & \multicolumn{5}{c}{Success rate (\%) $\uparrow$} & \multirow{2}{*}{\shortstack{Avg. len.\\$\uparrow$}} & \multirow{2}{*}{Speedup $\uparrow$} & \multirow{2}{*}{\shortstack{Latency\\(ms) $\downarrow$}} & \multirow{2}{*}{\shortstack{FLOPs\\(\%) $\downarrow$}} \\
\cmidrule(lr){2-6}
 & SR@1 & SR@2 & SR@3 & SR@4 & SR@5 &  &  &  & \\
\midrule
Dense & 92.8 & \textbf{83.6} & \textbf{73.5} & \textbf{62.8} & \textbf{55.1} & \textbf{3.678} & 1.00$\times$ & 84.24 & 100.0 \\
ADP & 92.4 & 81.5 & 70.3 & 60.9 & 52.5 & 3.576 & 1.14$\times$ & 77.12 & 88.0 \\
\rowcolor{pcpurple}
\ours{} & \textbf{93.8} & 83.5 & 72.8 & 62.2 & 53.7 & 3.660 & \textbf{1.20}$\times$ & \textbf{73.53} & \textbf{83.1} \\
\bottomrule
}
\end{table}

\method{} improves on ADP at every reported chain depth, including 1.2 points
at SR@5, while reducing remaining FLOPs from 88.0\% to 83.1\%.
Its average completed-chain length is 3.660, compared with 3.678 for Dense;
SR@5 is 53.7\% and 55.1\%, respectively.

\subsection{SimplerEnv Success Counts}
\label{app:simpler-details}

Tables~\ref{tab:appendix-simpler-bridge} and~\ref{tab:appendix-simpler-cogact}
give episode counts for the results in Table~\ref{tab:simpler-cogact}.
For Google Robot, Avg. SR weights the four tasks equally despite their
different episode counts.

\begin{table}[H]
\caption{\textbf{SimplerEnv Bridge success counts.} Carrot, Spoon, Cube, and Eggplant denote PutCarrot, PutSpoon, StackCube, and PutEggplant. Each task contains 24 episodes; Total reports successes over all 96 episodes.}
\label{tab:appendix-simpler-bridge}
\apptablefont

\fitapptable{lrrrrrrrr}{9}{
\toprule
\multirow{2}{*}{Method} & \multicolumn{4}{c}{Successes out of 24 $\uparrow$} & \multirow{2}{*}{\shortstack{Total\\$\uparrow$}} & \multirow{2}{*}{Speedup $\uparrow$} & \multirow{2}{*}{\shortstack{Latency\\(ms) $\downarrow$}} & \multirow{2}{*}{\shortstack{FLOPs\\(\%) $\downarrow$}} \\
\cmidrule(lr){2-5}
 & Carrot & Spoon & Cube & Eggplant &  &  &  & \\
\midrule
Dense & 8 & 10 & 1 & \textbf{23} & 42/96 & 1.00$\times$ & 75.07 & 100.0 \\
\rowcolor{pcpurple}
\ours{} & \textbf{9} & \textbf{12} & \textbf{3} & \textbf{23} & \textbf{47/96} & \textbf{1.32}$\times$ & \textbf{64.54} & \textbf{76.0} \\
\bottomrule
}
\end{table}

On Bridge, successes increase from 42 to 47 out of 96 episodes, with
76.0\% remaining FLOPs. The five additional successes occur on PutCarrot,
PutSpoon, and StackCube; PutEggplant is unchanged.

\begin{table}[H]
\caption{\textbf{SimplerEnv Google Robot success counts.} CogACT uses its native diffusion action expert. D.~Apple denotes DrawerApple. Total is episode-weighted; Macro SR weights the four task success rates equally.}
\label{tab:appendix-simpler-cogact}
\apptablefont
\fitapptable{lrrrrrrrrr}{10}{
\toprule
\multirow{2}{*}{Method} & \multicolumn{5}{c}{Successes / episodes $\uparrow$} & \multirow{2}{*}{\shortstack{Macro SR\\(\%) $\uparrow$}} & \multirow{2}{*}{Speedup $\uparrow$} & \multirow{2}{*}{\shortstack{Latency\\(ms) $\downarrow$}} & \multirow{2}{*}{\shortstack{FLOPs\\(\%) $\downarrow$}} \\
\cmidrule(lr){2-6}
 & PickCan & MoveNear & Drawer & D. Apple & Total &  &  &  & \\
\midrule
Dense & 276/300 & \textbf{208/240} & 156/216 & \textbf{57/108} & \textbf{697/864} & \textbf{75.92} & 1.00$\times$ & 64.07 & 100.0 \\
\rowcolor{pcpurple}
\ours{} & \textbf{281/300} & 206/240 & \textbf{157/216} & 49/108 & 693/864 & 74.39 & \textbf{1.44}$\times$ & \textbf{50.33} & \textbf{69.2} \\
\bottomrule
}
\end{table}

For CogACT, episode-weighted success changes from $697/864$ (80.67\%) to
$693/864$ (80.21\%), while the task average changes from 75.92\% to
74.39\%. PickCan, MoveNear, Drawer, and DrawerApple contribute $+5$, $-2$,
$+1$, and $-8$ successes, respectively.
\FloatBarrier

\clearpage
\section{LIBERO Ablation Studies}
\label{app:ablations}

All ablations evaluate OpenVLA-OFT on the four LIBERO suites, with 500 episodes
per suite. Each table reports success rates and the computation retained
by the corresponding configuration.

\subsection{Cumulative Components}
\begin{table}[H]
\caption{\textbf{Cumulative components on LIBERO.} Each row evaluates 2,000 episodes. Coarse-path Fresh-QK corresponds to pruned-path rescoring; the final row adds the protected coverage branch. The ADP ablation record reports 81.6\% FLOPs, compared with 81.3\% in Table~\ref{tab:performance-summary}.}
\label{tab:appendix-cumulative}
\apptablefont
\fitapptable{lrrrrrrr}{8}{
\toprule
\multirow{2}{*}{Configuration} & \multicolumn{5}{c}{Success rate (\%) $\uparrow$} & \multirow{2}{*}{Speedup $\uparrow$} & \multirow{2}{*}{\shortstack{FLOPs\\(\%) $\downarrow$}} \\
\cmidrule(lr){2-6}
 & Spatial & Object & Goal & Long & Avg. &  &  \\
\midrule
ADP & \textbf{99.4} & 98.0 & 96.4 & 91.2 & 96.25 & 1.23$\times$ & 81.6 \\
+ Progress conditioning & 99.2 & 98.0 & 97.2 & 91.6 & 96.50 & 1.14$\times$ & 87.8 \\
+ Coarse-path Fresh-QK & 99.2 & \textbf{98.4} & 97.6 & 91.0 & 96.55 & 1.24$\times$ & 80.4 \\
\rowcolor{pcpurple}
+ Coverage branch (\ours{}) & 98.8 & 97.6 & \textbf{98.0} & \textbf{94.2} & \textbf{97.15} & \textbf{1.39}$\times$ & \textbf{71.8} \\
\bottomrule
}
\end{table}

Progress conditioning raises average success from 96.25\% to 96.50\%,
with remaining FLOPs increasing from 81.6\% to 87.8\%. Coarse-path Fresh-QK reaches 96.55\% and 1.24$\times$
speedup, but lowers Long success from 91.6\% to 91.0\%. The coverage branch
then reaches 94.2\% on Long at 1.39$\times$ speedup. These configurations
complement the fixed-schedule controls in Table~\ref{tab:component_ablation}.

\subsection{Pruning Layer and Token Schedule}
\begin{table}[H]
\caption{\textbf{Pruning-layer and token-schedule ablations.} Each row evaluates 2,000 episodes. The coarse-path token schedules retain $256$; $307\rightarrow154$; $307\rightarrow230\rightarrow154$; and $307\rightarrow256\rightarrow205\rightarrow154$ tokens, respectively. Shading marks the selected two-event configuration with its second event at L12.}
\label{tab:layer-knife-ablation}
\apptablefont

\fitapptable{lrrrrrrr}{8}{
\toprule
\multirow{2}{*}{Setting} & \multicolumn{5}{c}{Success rate (\%) $\uparrow$} & \multirow{2}{*}{Speedup $\uparrow$} & \multirow{2}{*}{\shortstack{FLOPs\\(\%) $\downarrow$}} \\
\cmidrule(lr){2-6}
 & Spatial & Object & Goal & Long & Avg. &  &  \\
\midrule
\multicolumn{8}{l}{\textbf{Second pruning layer: two events, $307\rightarrow154$ tokens}} \\
L4 & \textbf{99.8} & 97.2 & 97.2 & 91.4 & 96.40 & \textbf{1.47}$\times$ & \textbf{68.0} \\
L8 & 99.2 & 97.2 & 97.6 & 92.4 & 96.60 & 1.43$\times$ & 69.9 \\
\rowcolor{pcpurple}
L12 & 98.8 & 97.6 & \textbf{98.0} & \textbf{94.2} & \textbf{97.15} & 1.39$\times$ & 71.8 \\
L16 & 99.2 & \textbf{98.0} & 97.6 & 92.0 & 96.70 & 1.36$\times$ & 73.6 \\
L20 & 98.8 & 97.6 & 97.2 & 91.4 & 96.25 & 1.33$\times$ & 75.5 \\
\midrule
\multicolumn{8}{l}{\textbf{Number of pruning events}} \\
1 event & \textbf{99.2} & 98.0 & 97.2 & 91.6 & 96.50 & 1.14$\times$ & 87.8 \\
\rowcolor{pcpurple}
2 events & 98.8 & 97.6 & \textbf{98.0} & \textbf{94.2} & \textbf{97.15} & 1.39$\times$ & 71.8 \\
3 events & \textbf{99.2} & \textbf{98.2} & 97.8 & 90.6 & 96.45 & 1.40$\times$ & 71.2 \\
4 events & 99.0 & \textbf{98.2} & 97.6 & 91.2 & 96.50 & \textbf{1.41}$\times$ & \textbf{71.0} \\
\bottomrule
}
\end{table}

Among two-event settings, L4 uses the fewest FLOPs but lowers Long success
by 2.8 points relative to L12; later second events also underperform L12.
Two events improve Long success by 2.6 points over one event. Three and four
events add at most 0.02$\times$ speedup while lowering Long success by 3.6 and
3.0 points. Each row specifies a complete coarse-path schedule, including
the pruning layers and retention ratios.

\clearpage
\setlength{\intextsep}{6pt plus 1pt minus 1pt}
\subsection{Active and Global Allocation}

\begin{table}[H]
\caption{\textbf{Active versus global allocation.} Split denotes active-context:full-instruction allocation. The pruning schedule and per-event token budgets are fixed. Shading marks the default 90:10 split.}
\label{tab:reserve-allocation}
\apptablefont

\fitapptable{lrrrrrrr}{8}{
\toprule
\multirow{2}{*}{Split} & \multicolumn{5}{c}{Success rate (\%) $\uparrow$} & \multirow{2}{*}{Speedup $\uparrow$} & \multirow{2}{*}{\shortstack{FLOPs\\(\%) $\downarrow$}} \\
\cmidrule(lr){2-6}
 & Spatial & Object & Goal & Long & Avg. &  &  \\
\midrule
100:0 & 99.2 & \textbf{98.0} & 97.8 & 92.6 & 96.90 & \textbf{1.39}$\times$ & \textbf{71.7} \\
50:50 & 99.0 & 97.8 & 98.2 & 91.6 & 96.65 & \textbf{1.39}$\times$ & \textbf{71.7} \\
80:20 & \textbf{99.6} & 97.4 & 98.0 & 93.8 & \textbf{97.20} & \textbf{1.39}$\times$ & 71.8 \\
\rowcolor{pcpurple}
90:10 & 98.8 & 97.6 & 98.0 & \textbf{94.2} & 97.15 & \textbf{1.39}$\times$ & 71.8 \\
0:100 & 98.8 & 97.4 & \textbf{98.4} & 92.0 & 96.65 & \textbf{1.39}$\times$ & 71.8 \\
\bottomrule
}
\end{table}

\begin{figure}[H]
  \centering
  \includegraphics[width=\linewidth]{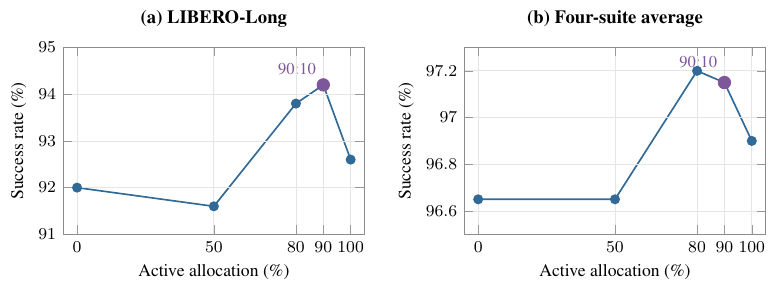}
  \caption{\textbf{Effect of the active allocation.} Success rates from
  Table~\ref{tab:reserve-allocation}. Purple markers denote the selected 90:10
  split. The panels use separate vertical scales.}
  \label{fig:reserve-allocation}
\end{figure}

The selected 90:10 split yields the best Long success: 2.2 points above
full-instruction-only and 1.6 above active-only selection. Its suite average
is 0.05 points below the best at 80:20. FLOPs remain within 71.7--71.8\%.

\subsection{Global Compute Budget}
\begin{table}[H]
\caption{\textbf{Global compute-budget sweep.} Avg. SR is the four-suite average.}
\label{tab:appendix-global-budget}
\apptablefont

\fitapptable{lrrr}{4}{
\toprule
\shortstack{FLOPs\\(\%) $\downarrow$} & \shortstack{Avg. SR\\(\%) $\uparrow$} & \shortstack{Long SR\\(\%) $\uparrow$} & \raisebox{5pt}[0pt][0pt]{Speedup $\uparrow$} \\
\midrule
\textbf{54.1} & 93.75 & 84.4 & \textbf{1.85}$\times$ \\
63.1 & 95.90 & 90.8 & 1.59$\times$ \\
\rowcolor{pcpurple}
71.8 & \textbf{97.15} & \textbf{94.2} & 1.39$\times$ \\
80.2 & 96.25 & 91.4 & 1.25$\times$ \\
\bottomrule
}
\end{table}

The 54.1\% and 63.1\% FLOPs settings reduce success, particularly on Long,
whereas 80.2\% offers no improvement over 71.8\%. The selected 71.8\% setting
has the best suite average and Long success in this grid, evaluated separately
from the integer-token sweep in the main paper.
\FloatBarrier

\section{Qualitative Analysis}
\label{app:additional-qualitative}

\begin{figure}[p]
  \centering
  \includegraphics[width=\linewidth]{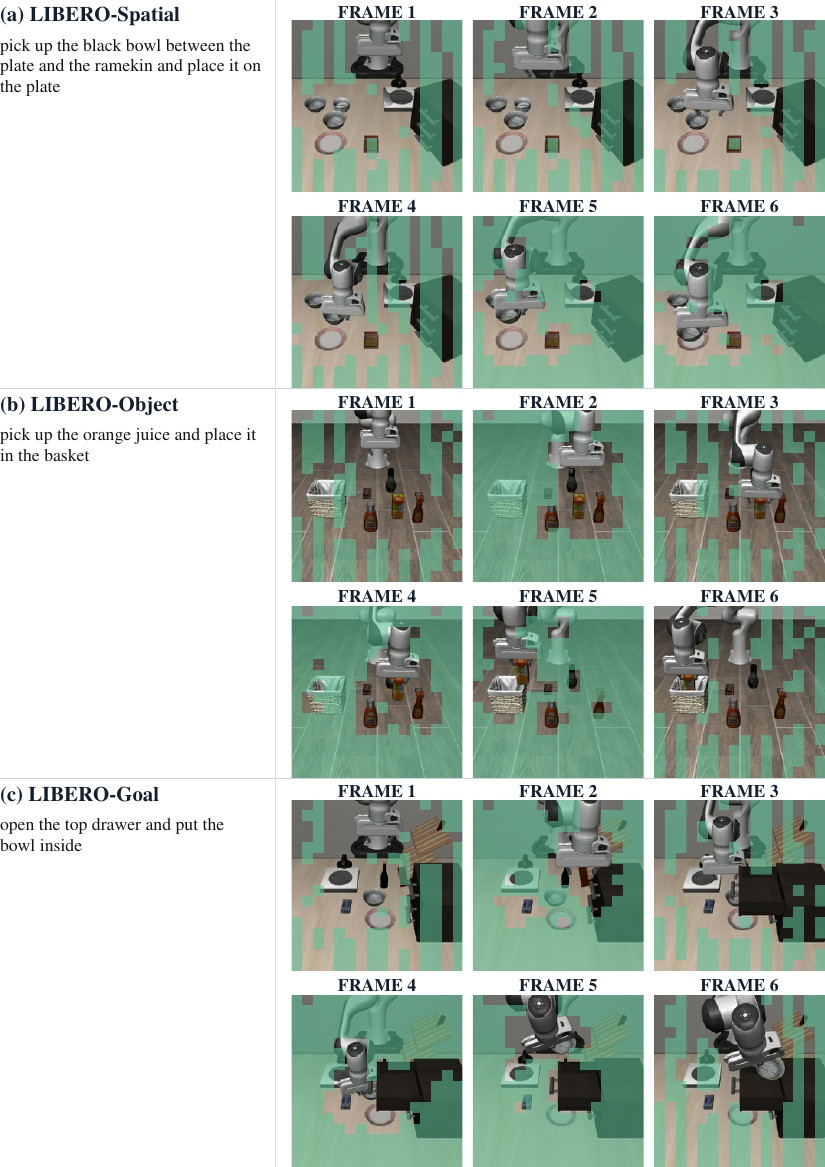}
  \caption{\textbf{LIBERO selection across three task types.} Spatial, Object,
  and Goal examples show changing retained regions within an instruction.
  Frames follow policy-query order; mint patches are pruned.}
  \label{fig:appendix-libero-qualitative}
\end{figure}

\begin{figure}[p]
  \centering
  \includegraphics[width=\linewidth]{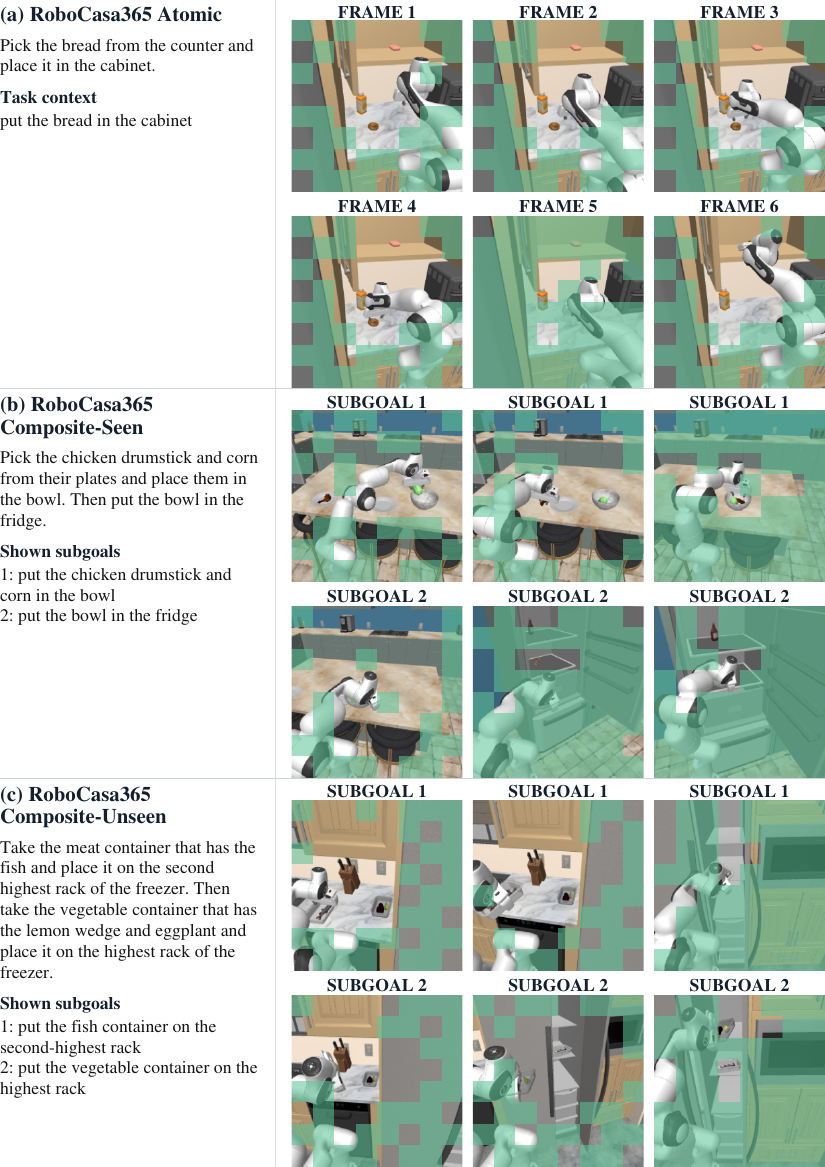}
  \caption{\textbf{RoboCasa365 atomic and compositional rollouts.} The composite
  examples include tracked subgoal transitions; the atomic example remains
  within one manipulation cycle. Mint patches are pruned.}
  \label{fig:appendix-robocasa-qualitative}
\end{figure}

\begin{figure}[p]
  \centering
  \includegraphics[width=\linewidth]{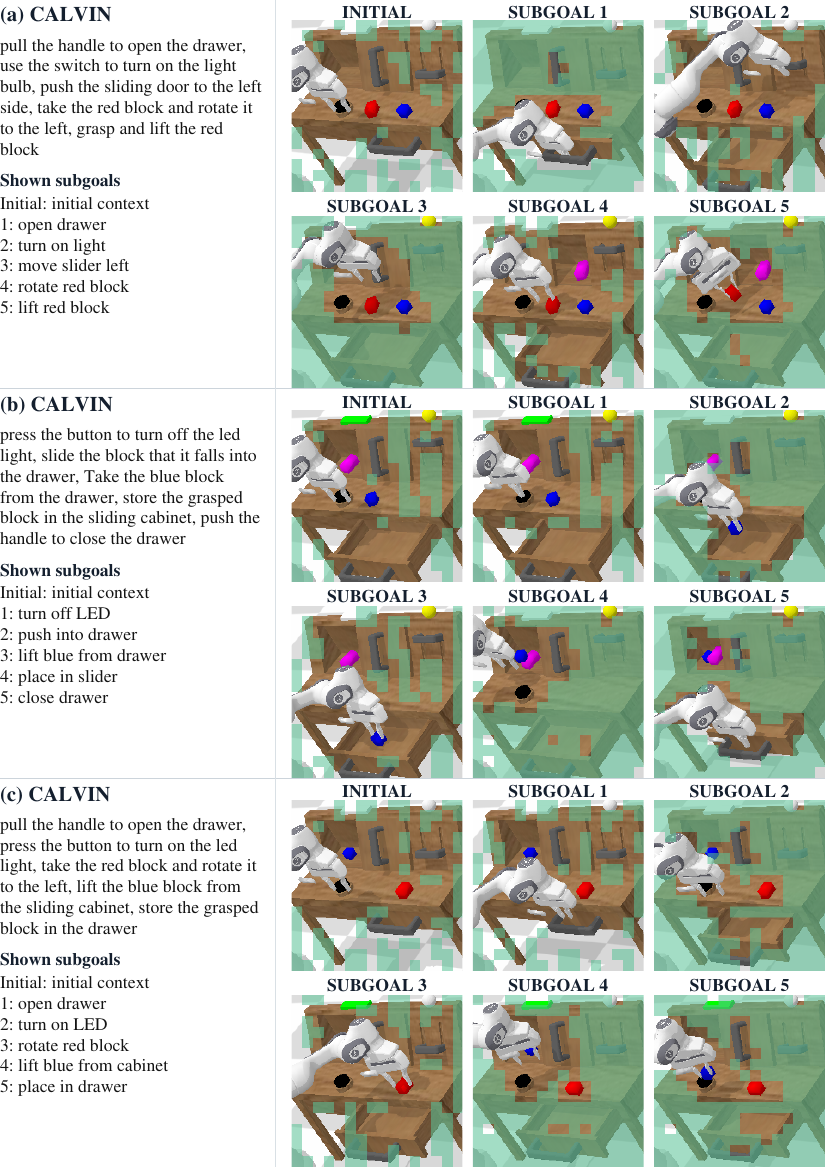}
  \caption{\textbf{CALVIN five-task chains.} Each successful chain shows its
  initial context and five successive subgoals. The active instruction context
  resets at native task boundaries. Mint patches are pruned.}
  \label{fig:appendix-calvin-qualitative}
\end{figure}

\begin{figure}[p]
  \centering
  \includegraphics[width=\linewidth]{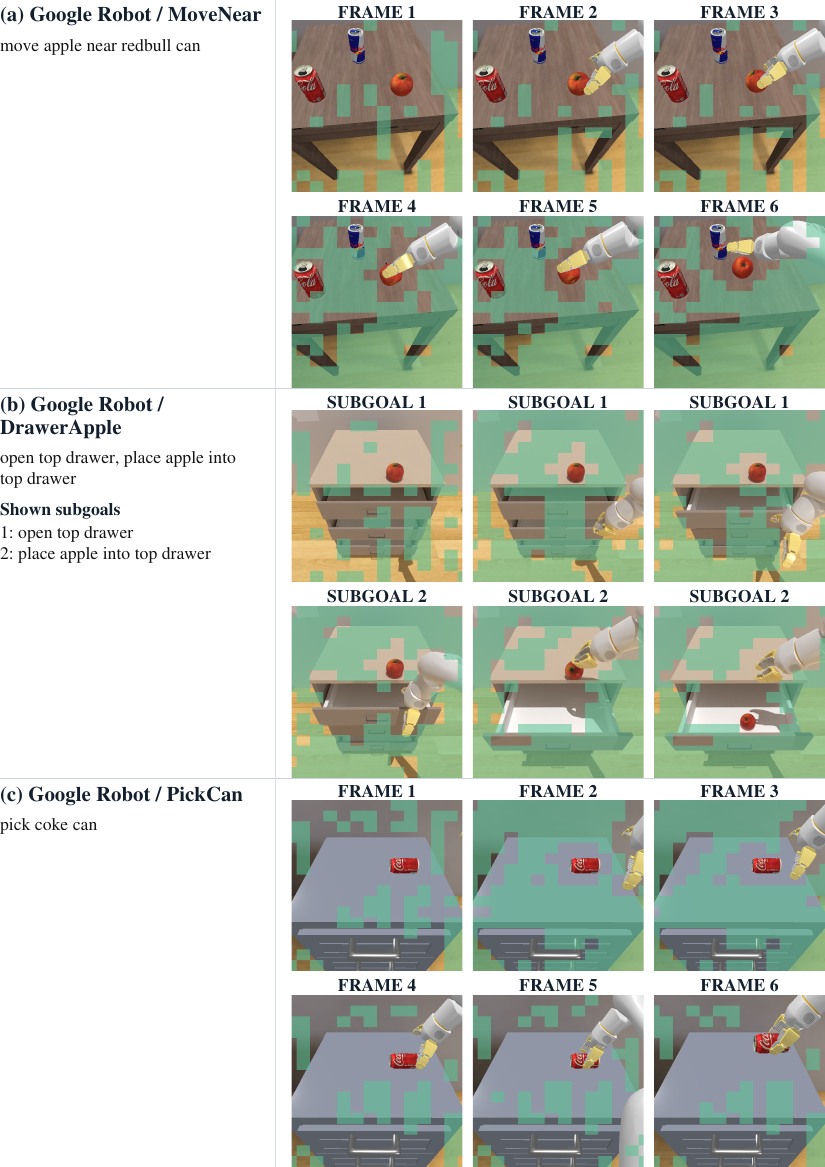}
  \caption{\textbf{CogACT on SimplerEnv.} MoveNear, DrawerApple, and PickCan
  examples use the unchanged diffusion action expert. DrawerApple switches
  context at its native instruction boundary. Mint patches are pruned.}
  \label{fig:appendix-cogact-qualitative}
\end{figure}

Figures~\ref{fig:appendix-libero-qualitative}--\ref{fig:appendix-cogact-qualitative}
show selected successful rollouts, with six policy-query frames per example
read left to right across the upper row, then the lower row. Mint patches
indicate pruned tokens.
\clearpage

\clearpage

\clearpage

\clearpage

\clearpage

\end{document}